\documentclass[letterpaper]{article} 
\usepackage{aaai2027}  
\usepackage[hyphens]{url}  
\usepackage{graphicx} 
\usepackage{natbib}  
\usepackage{caption} 
\usepackage{algorithm}
\usepackage{algorithmic}
\usepackage{amsmath}
\usepackage{amssymb}
\usepackage{amsthm}
\newtheorem{theorem}{Theorem}

\newtheorem{proposition}[theorem]{Proposition}
\usepackage{multirow}
\usepackage{subcaption}
\usepackage{colortbl}
\usepackage{xcolor}
\usepackage{array}
\usepackage{makecell}
\usepackage{enumitem}

\usepackage{newfloat}
\usepackage{listings}
\DeclareCaptionStyle{ruled}{labelfont=normalfont,labelsep=colon,strut=off} 
\floatstyle{ruled}
\newfloat{listing}{tb}{lst}{}
\floatname{listing}{Listing}

\usepackage{booktabs}

\title{Unified Neural Population Tokenization for Generalizable Decoding Across Recording Conditions}
\author{
    Ningling Ge\textsuperscript{\rm 1,\rm 2,\rm 3},
    Sicheng Dai\textsuperscript{\rm 1,\rm 2,\rm 3,\rm 5},
    Ziyi Wang\textsuperscript{\rm 1,\rm 2},
    Yu Zhu\textsuperscript{\rm 4}\corresponding,
    Shan Yu\textsuperscript{\rm 1,\rm 2,\rm 3}\corresponding
}
\affiliations{
    \textsuperscript{\rm 1}Institute of Automation, Chinese Academy of Sciences\\
    \textsuperscript{\rm 2}School of Artifcial Intelligence, University of Chinese Academy of Sciences\\
    \textsuperscript{\rm 3}State Key Laboratory of Brain Cognition and Brain-inspired Intelligence Technology\\
    \textsuperscript{\rm 4}Shanghai Artificial Intelligence Laboratory\\
    \textsuperscript{\rm 5}Beijing Academy of Artificial Intelligence\\
    geningling2023@ia.ac.cn, daisicheng2023@ia.ac.cn, wangziyi236@mails.ucas.ac.cn, zhuyu@pjlab.org.cn, shan.yu@nlpr.ia.ac.cn

}

\begin{document}

\maketitle

\begin{abstract}
Intracortical brain-computer interfaces require frequent recalibration as neural recordings drift across sessions. Self-supervised neural foundation models aim to eliminate this burden by learning representations from large multi-session data, yet none has achieved zero-shot cross-session decoding. We identify the tokenizer as a key bottleneck. Existing designs commonly introduce session-specific parameters that hinder generalization to unseen sessions. To address this, we introduce the Unified Tokenizer (UT), which contains no session-, subject-, or unit-specific parameters. UT applies a shared temporal encoder to each neuron independently, pools over the neuron dimension to produce a fixed-size representation regardless of population size, and compresses the result into a low-dimensional latent space. The tokenizer is trained with reconstruction and behavioral prediction losses. We prove permutation invariance and derive a finite-population bound on cross-condition token discrepancy. Empirically, on multi-session intracortical spiking recordings, UT recovers a stable latent manifold across sessions separated by over a year. When integrated into existing backbones (NDT2, NEDS), UT raises mean zero-shot cross-session decoding from near-chance (R$^2$ = $-0.01$) to R$^2$ = 0.31, improves few-shot adaptation by up to 58\%, and with only 30\% of calibration data, approaches the baseline that uses 60\%. These results suggest that tokenizer design can improve transfer across recording conditions. Code is available at https://github.com/NinglingGe/Unified-Neural-Population-Tokenization-for-Generalizable-Decoding-Across-Recording-Conditions.
\end{abstract}


\section{Introduction}

Intracortical brain-computer interfaces (iBCIs) have made substantial clinical progress, restoring speech in people with paralysis \citep{willett2023high, metzger2023high}, enabling cursor and robotic-arm control \citep{hochberg2006neuronal, collinger2013high}, and recovering functional limb movement \citep{bouton2016restoring, ajiboye2017restoration}. Yet everyday clinical deployment remains limited. Implanted-electrode recordings drift over time due to micromotion, glial scarring, and neuronal turnover \citep{polikov2005response, barrese2013failure}, causing decoders to degrade and requiring recalibration daily or multiple times per day \citep{jarosiewicz2015virtual, sussillo2016making}. Deploying iBCIs without this burden requires decoders that generalize zero-shot across sessions.

\begin{figure}
    \centering
    \includegraphics[width=\linewidth]{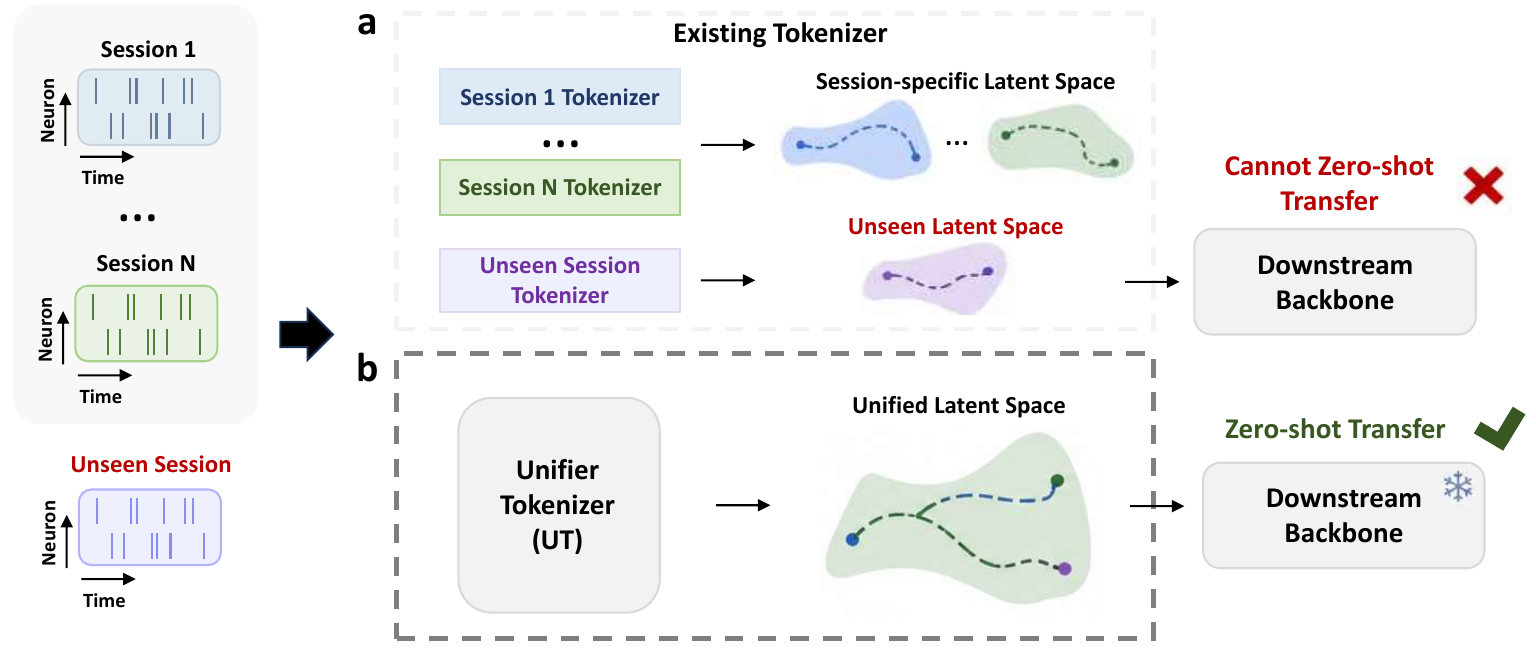}
    \caption{\textbf{Existing tokenizers vs.\ Unified Tokenizer.} (a) Session-specific tokenizers map each condition into a separate latent region; a new session falls outside the learned space and cannot transfer zero-shot. (b) UT uses a single shared tokenizer to map all conditions into a unified latent space, enabling zero-shot transfer.}
    \label{fig:intro}
\end{figure}


Increasing evidence links recording instability to drift of the low-dimensional neural manifold across sessions \citep{driscoll2017dynamic, rule2019causes}, even as the underlying computational structure is preserved \citep{gallego2020long, safaie2023preserved}. This challenge has motivated two broad strategies. \textbf{Manifold alignment} methods register session-specific latent spaces post hoc \citep{degenhart2020stabilization, farshchian2018adversarial, karpowicz2025stabilizing}, but still require per-session calibration data to estimate the registration transform. \textbf{Neural foundation models} pursue a different path, learning general-purpose representations from diverse multi-session corpora with the aim of transferring to new sessions without per-session recalibration \citep{ye2023neural, willeke2026omnimouse, zhang2024towards, zhang2025neural}. In practice, however, existing reconstruction-based neural foundation models have not demonstrated zero-shot cross-session decoding. The field has largely attributed this gap to insufficient data or limited model capacity \citep{willeke2026omnimouse, ye2026generalist, hong2026unibci}. We argue that this diagnosis is incomplete.


We identify \textbf{the tokenizer as a key bottleneck}. The tokenizer is the front-end module that converts raw neural recordings into the token sequence consumed by the backbone. It is also the only component that directly interfaces with the recording condition of each session. Existing tokenizers commonly introduce session-specific parameters at this interface. Variable-length neural populations are handled through unit padding \citep{zhang2024towards, zhang2025neural} or per-unit learnable embeddings \citep{azabou2023unified}. Session and subject identity is encoded through session-indexed context tokens \citep{hong2026unibci, ye2023neural} or per-session read-in projections \citep{sussillo2016lfads, pandarinath2018inferring}. The consequence is that representations become tightly coupled to the recording condition under which they were produced. Each session occupies a disconnected region in representation space, and an unseen session falls entirely outside the training distribution (Figure~\ref{fig:intro}(a))). Under such tokenizers, cross-session transfer is severely constrained regardless of backbone capacity or data scale, as the representation space does not inherently support generalization to unseen recording conditions.


This bottleneck, however, is not inevitable. Neuroscientific evidence shows that a stable, shared neural manifold persists at the population level within a subject over months to years \citep{safaie2023preserved, gallego2018cortical, gallego2020long}. If the underlying dynamics are stable across sessions, then a tokenizer that discards session-specific information while preserving population-level structure should recover this manifold without post-hoc alignment. Following this reasoning, we introduce the Unified Tokenizer (UT), a lightweight front-end containing no session-, subject-, or unit-specific parameters at any stage (Figure~\ref{fig:intro}(b)). UT applies a shared temporal encoder to each neuron independently and pools over the neuron dimension to produce a fixed-size representation regardless of population size. The pooled representation is then compressed into a low-dimensional latent space trained with reconstruction and behavioral prediction losses. Under established neuroscientific priors on cortical populations, we derive a finite-population bound showing that cross-condition token discrepancy decreases as population size grows. Empirically, UT recovers a stable latent manifold across sessions separated by over a year. Paired with existing self-supervised backbones, replacing only the tokenizer raises mean zero-shot $R^2$ from $-0.01$ to $0.31$, reaching $0.41$ on Subject M. In the few-shot regime, UT improves adaptation by up to 58\% and with only 30\% of calibration data, approaches the baseline that uses 60\%. Our contributions are threefold.

\begin{itemize}
    \item We identify the tokenizer as a key bottleneck for cross-session transfer and show that replacing only the tokenizer enables zero-shot decoding where existing methods fail.

    \item We propose UT, a condition-agnostic tokenizer that contains no session-, subject-, or unit-specific parameters. We prove its permutation invariance and, under established neuroscientific priors, derive a finite-population bound on cross-condition token discrepancy.

    \item We design UT to be backbone-agnostic and empirically demonstrate consistent improvements in zero-shot and few-shot decoding when integrated with existing self-supervised foundation models. With 30\% of calibration data, UT approaches baselines trained on 60\%.
\end{itemize}

\section{Related Work}

\textbf{Generative Pre-training Foundation Models for BCI.}
Foundation models for spiking activity have scaled from single-session pretraining to multi-session corpora spanning hundreds of sessions. NDT \cite{ye2021representation} and its successor NDT2 \cite{ye2023neural} pair a spatiotemporal Transformer with masked autoencoding and learned context embeddings for session, subject, and task. NEDS \cite{zhang2025neural} extends this paradigm by unifying multi-session encoding and decoding under a single objective and reports emergent brain-region prediction from neuron embeddings. Neuroformer \cite{antoniades2024neuroformer} couples spiking activity with behavioral and stimulus modalities under a generative pre-training objective. Recent work pushes scale and latency further, with \citet{willeke2026omnimouse} training on 150B tokens from 323 mouse sessions and \citet{ryoogeneralizable} adopting a state-space model for real-time spike-level decoding. These approaches share a common strategy of pretraining on diverse multi-session data with self-supervised objectives, on the premise that sufficient scale will yield transferable representations. Yet despite spanning hundreds of sessions and billions of tokens, none has demonstrated zero-shot transfer to unseen sessions. Their input mappings from neurons to tokens remain tied to a specific neuron set, forcing additional fine-tuning on each unseen session. We view this dependence as a key bottleneck in current self-supervised foundation models.

\textbf{Neural Representation Learning and Tokenization.}
Existing approaches to this bottleneck fall into two families that share the same limitation. The first parameterizes the input mapping itself. LFADS \cite{pandarinath2018inferring} and its successors \cite{karpowicz2025stabilizing, zhang2025neural} fit per-session read-in matrices, while POYO \cite{azabou2023unified} fits per-unit embeddings. In both cases, the parameter count grows with the recording conditions. The second family shapes the latent space post hoc. CEBRA \cite{schneider2023learnable} uses behaviorally supervised contrast, RAVE \cite{jude2022robust} performs unsupervised alignment, and latent stitching \cite{dabagia2023aligning} maps between independently fitted latents. Behaviorally constrained latent variable models such as PSID \cite{sani2021modeling} and TNDM \cite{hurwitz2021targeted} extract task-relevant neural subspaces but are fit per session. The recent PNBA framework \cite{zhu2025neural} is most related to our setting. It also leverages behavioral information together with neural encoders to uncover consistent neural representations, but learns a separate behavioral representation and probabilistically aligns the neural and behavioral distributions. Neuroscientific evidence shows that low-dimensional dynamics are preserved across individuals performing the same task \cite{gallego2018cortical, gallego2020long, safaie2023preserved}, indicating that a unified latent space is recoverable in principle. Yet in the methods above, cross-session overlap emerges only after a calibration or alignment stage. 

UT departs from both families by using a single parameter-shared map free of per-session or per-unit parameters, requiring neither per-condition calibration nor post-hoc alignment. A lightweight behavioral prediction loss supervises the latent directly, without requiring a separate behavioral representation for alignment.


\begin{figure*}[t]
    \centering
    \includegraphics[width=0.88\textwidth]{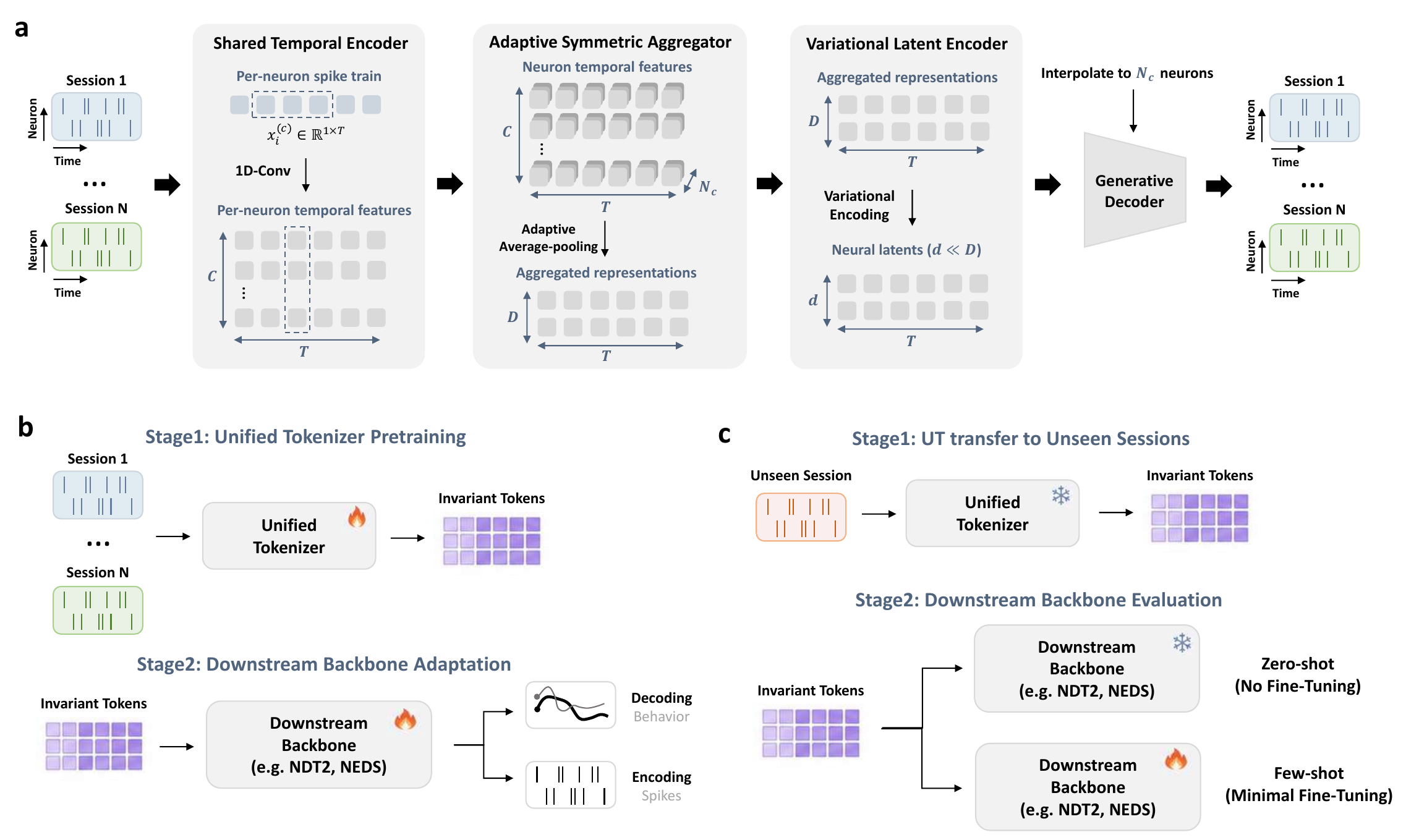}
    \caption{
    \textbf{Unified Tokenizer architecture, pretraining, and generalization.} (a) UT comprises a shared temporal encoder, an adaptive symmetric aggregator, and a variational latent encoder, mapping variable-size neural populations to fixed-shape, permutation-invariant tokens designed to remain stable across recording conditions. (b) UT is first pretrained to learn a unified neural latent space; frozen UT latents then provide standardized inputs for backbone pretraining on decoding and encoding. (c) Generalization is evaluated in two modes, with both UT and backbone frozen for zero-shot transfer, and UT frozen while only the backbone is fine-tuned for few-shot adaptation.
    }
    \label{fig:architecture}
\end{figure*}

\section{Method}

\subsection{Problem Setting}
\label{sec:formulation}

Let $\mathcal{C}$ index a set of recording conditions, where each $c \in \mathcal{C}$ denotes a unique combination of subject, session, and electrode configuration. Under condition $c$, simultaneous spiking activity is recorded from $N_c$ neurons over $T$ time bins, producing $\mathbf{X}^{(c)} \in \mathbb{R}^{N_c \times T}$ together with a behavioral signal $\mathbf{Y}^{(c)} \in \mathbb{R}^{q \times T}$. The neuron count $N_c$ varies across conditions, and there is no canonical correspondence between the $i$-th channel of $c_1$ and any channel of $c_2$ \cite{gallego2020long, jude2022robust}.

A tokenizer is a map
\begin{equation}\label{eq:tokenizer_def}
    \mathcal{T}: \bigcup_{N \in \mathbb{N}} \mathbb{R}^{N \times T} \longrightarrow \mathbb{R}^{d \times T},
    \qquad \mathbf{Z}^{(c)} = \mathcal{T}(\mathbf{X}^{(c)}),
\end{equation}
that turns variable-shape population observations into a fixed-shape token sequence consumed by a downstream backbone. We seek a tokenizer with three properties, namely a fixed output shape regardless of population size, invariance to neuron ordering, and controllable discrepancy across recording conditions under explicit statistical assumptions. These properties make the same tokenizer applicable to an unseen condition without per-condition adaptation.

\subsection{Neuroscientific Priors}
\label{sec:priors}

Three well-established properties of cortical populations motivate these requirements and constrain the design.

\textbf{(1) Low-dimensional latent dynamics.}
The majority of variance in population spiking activity resides within a low-dimensional manifold whose intrinsic dimension is far smaller than the number of recorded neurons \cite{gallego2017neural, cunningham2014dimensionality, churchland2012neural}. This manifold and its dynamics remain stable over weeks to months, even as the mapping from individual neurons to the manifold drifts continuously \cite{gallego2020long, rule2019causes}. We formalize this with a shared latent process $\{z_t\}_{t=1}^{T}$ in $\mathbb{R}^{p}$ with $p \ll \min_c N_c$, evolving as
\begin{equation}\label{eq:dynamics}
    z_t = F(z_{t-1}) + w_t,
\end{equation}
where $F$ is a transition map shared across recording conditions. Each neuron's activity relates to the latent state through a condition-specific tuning function $x_{i,t}^{(c)} = f_i^{(c)}(z_t) + \varepsilon_{i,t}$.

\textbf{(2) Behavioral relevance of the latent state.}
Low-dimensional projections of population activity predict reach kinematics, cursor velocity, and grasp force with high accuracy \cite{gallego2020long, churchland2012neural, pandarinath2018inferring}. We express this relationship as
\begin{equation}\label{eq:readout}
    y_t = h(z_t) + \eta_t.
\end{equation}
Here behavior provides a task-relevant proxy for the latent dynamics and a training signal for UT. We do not require $h$ to identify the complete neural latent state, and Proposition~\ref{prop:main} below does not rely on noise-free or exactly matched behavior.

\textbf{(3) Unordered, variable-size population observations.}
Recorded neurons have no canonical ordering or one-to-one correspondence across conditions, while population-level patterns can remain stable despite turnover in the observed units \cite{gallego2020long, rule2019causes}. This motivates applying the same neuron-wise map to every channel and aggregating the resulting features with a symmetric operation. Note that this symmetry refers to the architecture, not to a statistical assumption of exchangeability or independence. Neuron ordering is irrelevant by construction, whereas the convergence rate derived in Proposition 1 below requires an additional condition on neural dependence.

Together, these priors motivate a tokenizer that preserves task-relevant population information without neuron-, session-, or subject-indexed parameters. They do not imply equal token distributions across recording conditions.

\subsection{Unified Tokenizer}
\label{sec:method}

Based on these priors, we introduce the Unified Tokenizer (UT), an architecture that recovers the shared latent state while remaining agnostic to neuron identity and count. UT comprises three modules (Figure~\ref{fig:architecture}) with all parameters shared across neurons and recording conditions, trained end-to-end.

\textbf{Shared Temporal Encoder ($\phi_\theta$).}
Each neuron's spike train $x_i^{(c)} \in \mathbb{R}^{1 \times T}$ is processed separately by a parameter-shared one-dimensional convolutional network with residual connections, producing per-neuron temporal features $\tilde{\mathbf{h}}_i^{(c)} = \phi_\theta(x_i^{(c)}) \in \mathbb{R}^{C \times T}$. Stacking across neurons yields $\tilde{\mathbf{H}}^{(c)} \in \mathbb{R}^{N_c \times C \times T}$. Applying the same deterministic map to every neuron makes this stage permutation-equivariant and introduces no neuron- or condition-indexed parameters. Parameter sharing alone, however, does not imply that feature distributions are identical across conditions.

\textbf{Adaptive Symmetric Aggregator ($\mathrm{Agg}$).}
Adaptive average-pooling along the neuron dimension, applied independently for each channel and time bin, maps $\tilde{\mathbf{H}}^{(c)} \in \mathbb{R}^{N_c \times C \times T}$ to a fixed-size tensor $\mathbf{H}^{(c)} \in \mathbb{R}^{D \times T}$ with $D=C$. The output shape is independent of $N_c$, and the pooled representation is exactly invariant to neuron ordering. Changing the recorded population can change the average; its finite-neuron stability is quantified below rather than assumed away.

\textbf{Variational Latent Encoder ($\rho$).}
A variational autoencoder compresses the aggregated representation $\mathbf{H}^{(c)}$ into a low-dimensional latent of size $d \times T$ with $d \ll D$, parameterized as a diagonal Gaussian posterior $q_\xi(\mathbf{Z} \mid \mathbf{H}^{(c)})$. We denote by $\rho$ the deterministic map sending $\mathbf{H}^{(c)}$ to the posterior mean of $q_\xi$, and define the output tokens at inference as
\begin{equation}
    \mathbf{Z}^{(c)} \;=\; \rho(\mathbf{H}^{(c)}) \;\in\; \mathbb{R}^{d \times T}.
\end{equation}
During training, a generative decoder reconstructs $\hat{\mathbf{X}}^{(c)} \in \mathbb{R}^{N_c \times T}$ from sampled latents via adaptive interpolation that maps the fixed-dimensional latent back to $N_c$ neurons. The only condition-specific input to the decoder is the scalar $N_c$; the encoder uses no neuron identity or per-unit parameter. The decoder is discarded at inference.

\noindent Composing the three modules, UT takes the form
\begin{equation}\label{eq:tokenizer}
    \mathcal{T}(\mathbf{X}^{(c)})_t \;=\; \rho\!\Big(\mathrm{Agg}\!\big(\{\phi_\theta(x_{i,\,\cdot}^{(c)})\}_{i=1}^{N_c}\big)\Big)_t.
\end{equation}

\begin{proposition}[Permutation invariance and finite-neuron stability]
\label{prop:main}
Let $\mathcal{T}$ be defined by Equation~\eqref{eq:tokenizer} with average pooling. Assume that the posterior-mean map $\rho$ is $L_\rho$-Lipschitz.

\emph{(i) Permutation invariance.} For every permutation $\pi$ of the neuron indices, $\mathcal{T}(\pi\mathbf{X}^{(c)})=\mathcal{T}(\mathbf{X}^{(c)})$.

\emph{(ii) Finite-neuron conditional stability.} Suppose conditions $c_1$ and $c_2$ share the latent trajectory $z_{1:T}$ in a common coordinate system. Assume finite conditional second moments and define
\begin{equation}
    \begin{aligned}
        \boldsymbol{\mu}_c&:=\mathbb{E}[\mathbf{H}^{(c)}\mid z_{1:T}],
        &\Delta_{12}&:=\|\boldsymbol{\mu}_{c_1}-\boldsymbol{\mu}_{c_2}\|_F,\\
        S_c^2&:=\mathbb{E}[\|\mathbf{H}^{(c)}-\boldsymbol{\mu}_c\|_F^2
        \mid z_{1:T}].
    \end{aligned}
\end{equation}
For any joint distribution of the two recordings conditional on $z_{1:T}$,
\begin{equation}\label{eq:finite-neuron-bound}
    \begin{aligned}
        &\left(\mathbb{E}[\|\mathbf{Z}^{(c_1)}-\mathbf{Z}^{(c_2)}\|_F^2
        \mid z_{1:T}]\right)^{1/2}\\
        &\qquad\leq L_\rho(\Delta_{12}+S_{c_1}+S_{c_2}).
    \end{aligned}
\end{equation}
If the features $\tilde{\mathbf{h}}_i^{(c)}$ are conditionally independent within each condition, they need not be identically distributed. In this case, $S_c=\sqrt{\overline{V}_c/N_c}$, where $\overline{V}_c$ is the average conditional feature variance defined in Appendix S.1. If $\Delta_{12}=0$ and $\overline{V}_c$ is bounded, the discrepancy is $O(N_{c_1}^{-1/2}+N_{c_2}^{-1/2})$. Appendix S.1 gives the corresponding weak-dependence condition.
\end{proposition}

Here $\Delta_{12}$ measures encoded-population mismatch, and $S_c$ measures finite-neuron aggregation fluctuations. The bound allows correlated neurons. The $N_c^{-1/2}$ rate requires independence or weak aggregate dependence. The result applies to matched latent trajectories and does not imply unconditional alignment or downstream accuracy. Appendix S.1 provides the proof.

\textbf{Training objectives.} UT is optimized with the composite loss
\begin{equation}\label{eq:loss}
    \mathcal{L} = \mathcal{L}_{\mathrm{recon}} + \beta \cdot \mathcal{L}_{\mathrm{KL}} + \lambda \cdot \mathcal{L}_{\mathrm{behav}}.
\end{equation}
The reconstruction term $\mathcal{L}_{\mathrm{recon}} = \mathbb{E}[\lVert \mathbf{X}^{(c)} - \hat{\mathbf{X}}^{(c)} \rVert_2^2]$ encourages the latent to retain population activity. The KL term $\mathcal{L}_{\mathrm{KL}} = D_{\mathrm{KL}}(q_\xi(\mathbf{Z} \mid \mathbf{H}^{(c)}) \,\|\, \mathcal{N}(0,I))$ regularizes the latent geometry toward a shared prior. The behavioral prediction loss $\mathcal{L}_{\mathrm{behav}} = \mathbb{E}[\lVert \mathbf{Y}^{(c)} - \hat{\mathbf{Y}}^{(c)} \rVert_2^2]$, computed from a lightweight linear readout, encourages task-relevant dynamics. These objectives empirically promote comparable representations across conditions, but Proposition~\ref{prop:main} does not assume that they eliminate the encoded-population mismatch $\Delta_{12}$. No pairwise cross-condition alignment or domain-adversarial loss is used.

\subsection{Integration with Foundation Model Backbones}
\label{sec:integration}

The token sequence $\mathbf{Z}^{(c)} \in \mathbb{R}^{d \times T}$ produced by UT provides a standardized input interface for sequence-modeling backbones. We evaluate UT with the masked-autoencoder framework of NDT2 \citep{ye2023neural} and the encoding--decoding foundation model NEDS \citep{zhang2025neural}. Because UT's output is condition-agnostic, the same tokenizer and backbone apply to held-out conditions without modification. Proposition~\ref{prop:main} characterizes when the resulting tokens are stable under finite neural sampling; the zero-shot and few-shot performance of the complete pipeline is evaluated empirically in Section~\ref{sec:exp}.


\section{Experiments}
\label{sec:exp}

We first assess whether the tokenizer alone produces consistent representations across conditions, then measure how this consistency transfers to behavioral decoding and neural reconstruction when UT is coupled with self-supervised backbones.

\begin{figure}[t]
\centering
\begin{subfigure}[t]{0.95\linewidth}
    \includegraphics[width=\linewidth]{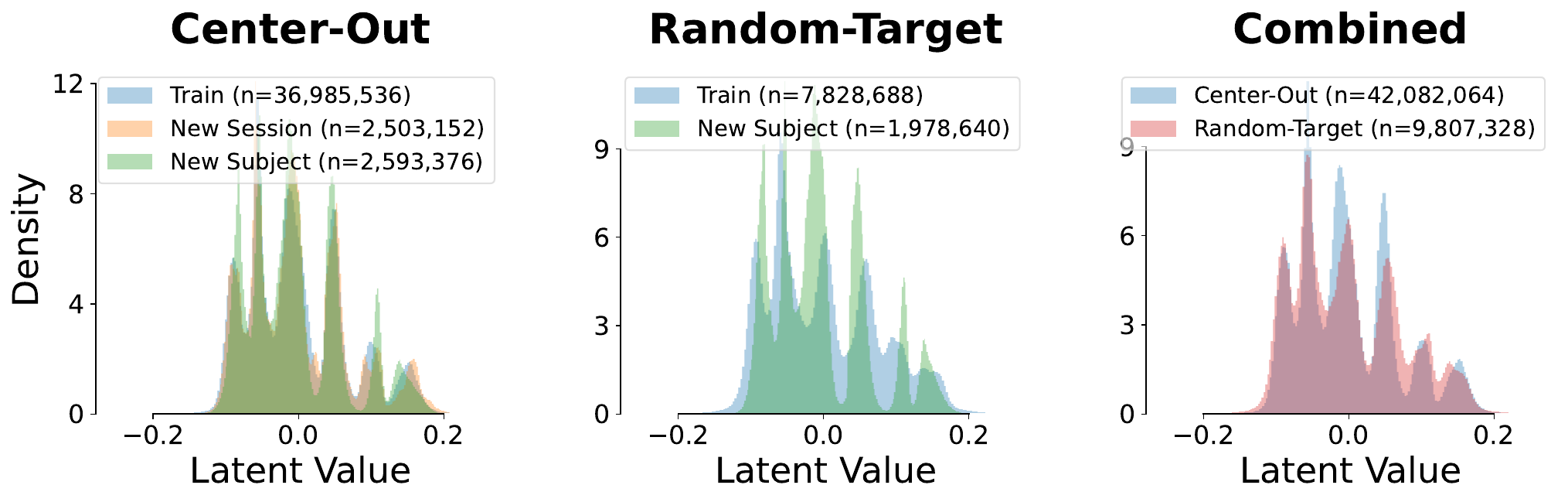}
    \caption{UT latent distributions}
\end{subfigure}
\begin{subfigure}[t]{0.98\linewidth}
    \includegraphics[width=\linewidth]{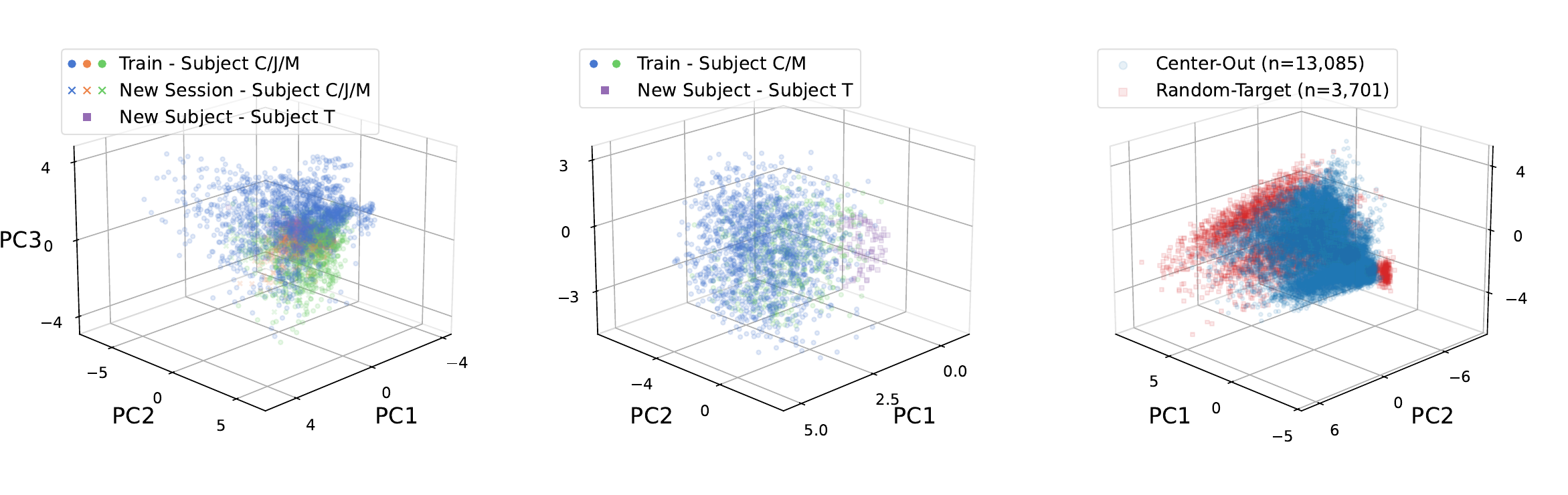}
    \caption{PCA projections of UT latents}
\end{subfigure}
\caption{\textbf{Qualitative token geometry.} (a) UT latent distributions and (b) PCA projections of UT latents under different conditions. Each color denotes a distinct recording condition.}
\label{fig: tok_vis}
\end{figure}

\subsection{Experimental Setup}
\label{sec:exp-setup}

\textbf{Datasets.}
We use publicly available primate electrophysiology datasets~\cite{perich2017altered}, previously used to study motor cortical dynamics~\cite{perich2018neural, gallego2020long, glaser2018population, pandarinath2018latent} and to benchmark neural decoding methods~\cite{pei2021neural, azabou2023unified}. Recordings were collected from primary motor cortex (M1) and dorsal premotor cortex (PMd) of four macaque subjects performing two motor tasks, center-out reaching and random-target reaching. The corpus spans 117 sessions and 11{,}557 neurons, with sessions covering up to three years.

\begin{figure}[t]
\centering

\begin{subfigure}[t]{\linewidth}
    \centering
    \includegraphics[width=0.95\linewidth,height=3.0cm]{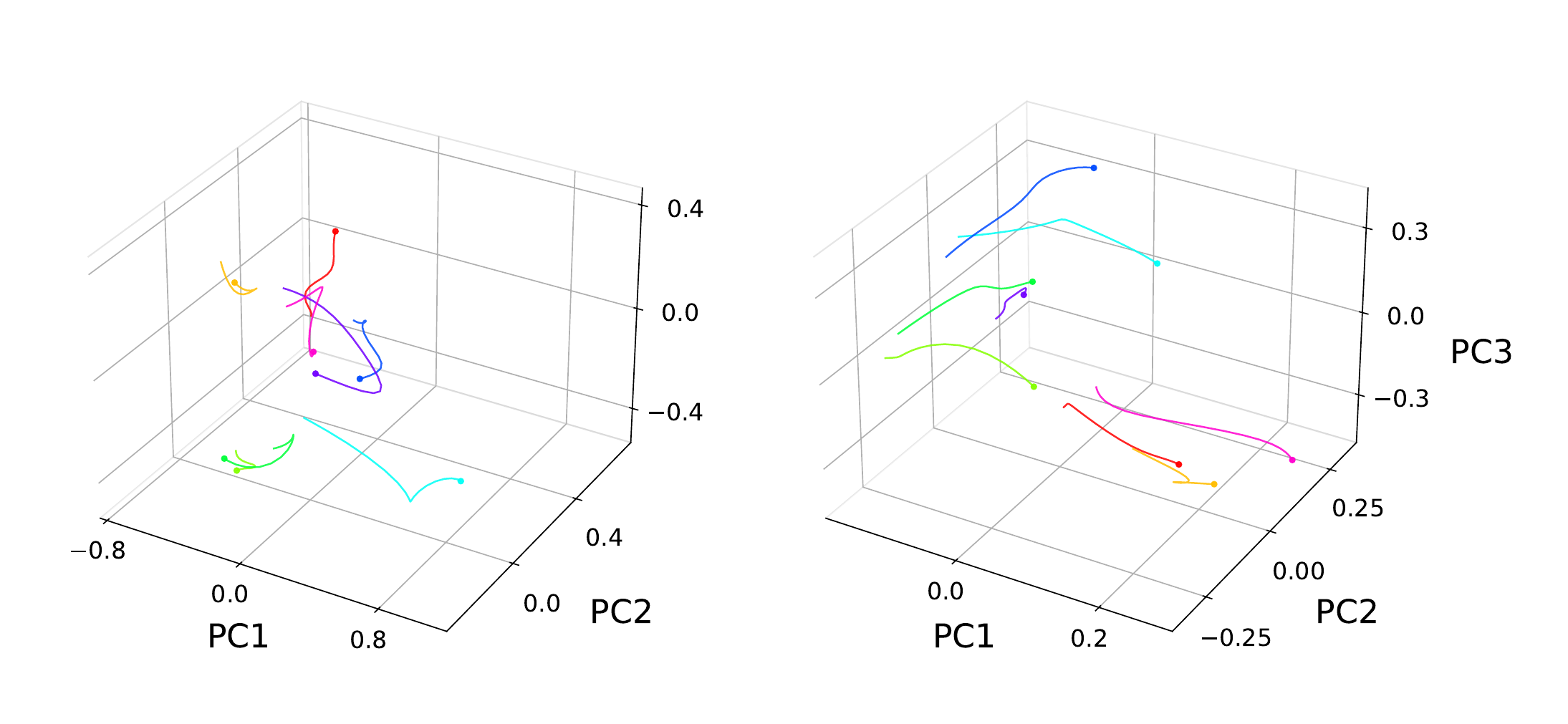}
    \caption{PCA projections of firing rates}
\end{subfigure}

\begin{subfigure}[t]{\linewidth}
    \centering
    \includegraphics[width=0.95\linewidth,height=3.0cm]{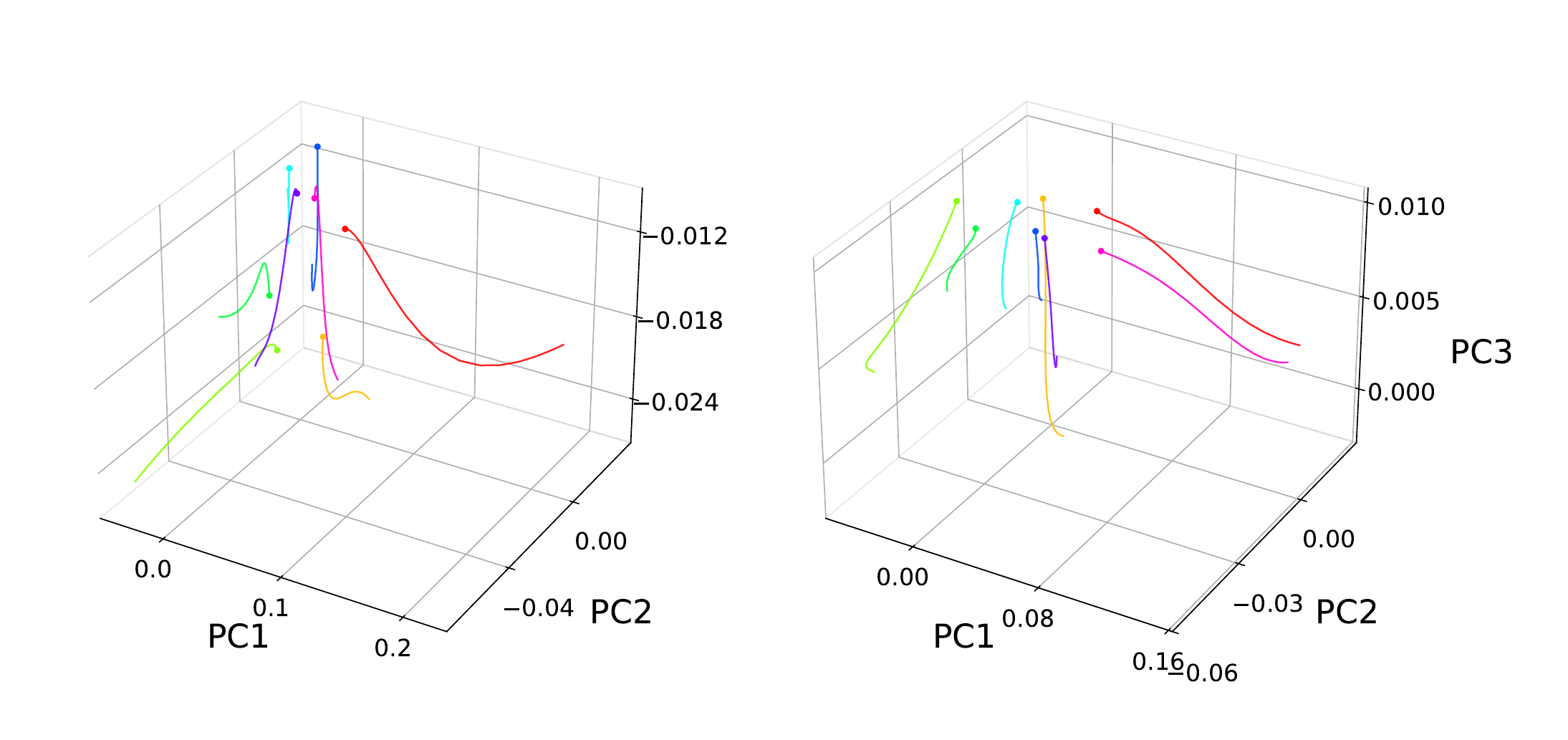}
    \caption{PCA projections of UT latents}
\end{subfigure}

\caption{\textbf{Long-term cross-session manifold consistency.} PCA projections are shown for (a) firing rates and (b) UT latents from two center-out sessions over 500 days apart; colors denote reach directions. Despite strong firing-rate drift, UT preserves a consistent latent manifold.}
\label{fig:consistency}
\end{figure}

\textbf{Baselines.}
We adopt NDT2~\citep{ye2023neural} and NEDS~\citep{zhang2025neural} as representative backbone models. Both are reconstruction-based, matching UT's training objective and allowing integration without modifying the pretraining loss. We compare both the tokenizer-level representations and the end-to-end performance of the full UT+backbone pipelines against the original models.

\textbf{Evaluation Metrics.}
Following the two-stage evaluation protocol described above, we assess performance at both the tokenizer and full-pipeline levels. At the tokenizer level, cross-condition consistency is measured by canonical correlation (CC) between latent dynamics extracted under different conditions without fine-tuning~\cite{safaie2023preserved}. For the full pipeline, behavioral decoding is reported as the coefficient of determination ($R^2$). Neural encoding is assessed with the suite of metrics used in neural generation models~\cite{kapoor2024latent, ge2026energy}. At the single-neuron level, we report RMSE of the mean and standard deviation of the inter-spike-interval (ISI) distribution. At the population level, we report RMSE of pairwise correlation and KL divergence of spike count distributions.

\begin{table*}[t]
\centering

\small
\setlength{\tabcolsep}{7pt}
\renewcommand{\arraystretch}{1.15}
\begin{tabular}{c l cccc}
\toprule
\multirow{4}{*}{\makecell[l]{\textbf{Within-Subject} \\ \textbf{Pair}}}
  & \textit{Method}
  & \textit{Subject C} & \textit{Subject J} & \textit{Subject M} & \textit{Averaged} \\
\cmidrule(l){2-6}
  & NDT2
  & $0.3681 \pm 0.0139$
  & $0.3213 \pm 0.0661$
  & $0.3796 \pm 0.0912$
  & $0.3563 \pm 0.0422$ \\
  
  & NEDS
  & $0.6445 \pm 0.0851$
  & $0.5588 \pm 0.0731$
  & $0.6258 \pm 0.1169$
  & $0.6097 \pm 0.0917$ \\
  
  & UT (Ours)
  & $\mathbf{0.6875 \pm 0.0609}$
  & $\mathbf{0.6015 \pm 0.0328}$
  & $\mathbf{0.8673 \pm 0.0500}$
  & $\mathbf{0.7188 \pm 0.0605}$ \\
  
\midrule

\multirow{4}{*}{\makecell[l]{\textbf{Cross-Subject} \\ \textbf{Pair}}}
  & \textit{Method}
  & \textit{Subject C-J} & \textit{Subject C-M} & \textit{Subject J-M} & \textit{Averaged} \\
\cmidrule(l){2-6}

  & NDT2
  & $0.2931 \pm 0.0151$
  & $0.2800 \pm 0.0039$
  & $0.3121 \pm 0.0401$
  & $0.2951 \pm 0.0892$ \\
  
  & NEDS
  & $0.4568 \pm 0.0668$
  & $0.5266 \pm 0.1136$
  & $0.5471 \pm 0.0005$
  & $0.5102 \pm 0.1215$ \\
  
  & UT (Ours)
  & $\mathbf{0.6831 \pm 0.0819}$
  & $\mathbf{0.7009 \pm 0.0147}$
  & $\mathbf{0.6986 \pm 0.0087}$
  & $\mathbf{0.6942 \pm 0.0366}$ \\
  
\bottomrule
\end{tabular}

\caption{\textbf{Canonical correlation ($\uparrow$) across held-out sessions of pretraining subjects.} We report the first (largest) canonical correlation coefficient for direction-matched same-subject and cross-subject session pairs among subjects C, J, and M. All evaluated sessions are held out from pretraining. Results are reported as mean $\pm$ standard deviation over all pairs. UT outperforms encoders of NDT2 and NEDS (Wilcoxon, $p < 0.001$). \textbf{Bold} denotes the best result per column.}
\label{tab:canon_corr}

\end{table*}

\textbf{Training Settings.}
To isolate the contribution of UT, all session-specific components are removed from the backbone when UT is used as the tokenizer. For UT+NDT2, session, subject, and task embeddings are discarded and no context injection is applied at any stage. For UT+NEDS, session and subject embeddings are removed entirely; per-session stitch encoders and decoders are replaced by a single shared linear projection. Only the neuron count of the target session is supplied during neural reconstruction. For baseline NDT2 and NEDS on an unseen session, the per-session read-in (sized to the unseen neuron count) and session embeddings remain untrained. Detailed settings are provided in Supp.~Section~S.4 and Supp.~Table~\ref{supp:tab_backbone_protocol}.

\subsection{Tokenizer Analysis}
\label{sec:exp-tokenizer}

\textbf{Qualitative visualization of token geometry.}
UT generalizes to unseen conditions without adaptation, achieving a reconstruction $R^2$ of $0.75$ on the held-out subject (Supp. Figures~\ref{supp: fig_rawVSrecon} and~\ref{supp: fig_neuron_count_dist}). As shown in Figure~\ref{fig: tok_vis}, despite substantial variation in firing statistics and neuron counts across recording conditions, UT latents exhibit consistent distributions across sessions, subjects, and tasks, with PCA projections occupying overlapping regions in latent space. By contrast, NDT2 and NEDS latents remain more condition-dependent and show less cross-condition overlap (Supp. Figure~\ref{supp: fig_baseline_pca}).

\textbf{Quantitative consistency.} We quantify cross-condition consistency using canonical correlation (CC) between direction-matched representations from held-out sessions of pretraining subjects. Table~\ref{tab:canon_corr} includes within-subject and cross-subject session pairs among the seen subjects C, J, and M. Without target-session adaptation or pairwise alignment, UT significantly outperforms the NDT2 and NEDS encoders (Wilcoxon, $p<0.001$). UT also consistently falls between the within-session upper bound and the direction-shuffled lower bound, and remains above NEDS across neural modes (Supp. Figure~\ref{supp: fig_cc_vary_with_comps}). 

We further evaluate robustness to long-term recording drift using two sessions separated by over 500 days. Raw firing rates show clear drift in PCA space, whereas UT recovers a consistent latent manifold (Figure~\ref{fig:consistency}). NDT2 and NEDS show weaker alignment (Supp. Figure~\ref{supp:fig_baseline_manifold}), suggesting that UT is robust to long-term drift and can support downstream cross-session transfer. These results are consistent with the prediction of Proposition~\ref{prop:main} that token discrepancy decreases as population size grows under shared latent dynamics.

\begin{table*}[t]
\centering

\small
\setlength{\tabcolsep}{7pt}
\renewcommand{\arraystretch}{1.15}
\begin{tabular}{c l cccc}
\toprule
\multirow{6}{*}{\makecell{\textbf{Decoding} \\ ($R^{2}$ $\uparrow$)}}
  & \textit{Method}
  & \textit{Subject C} & \textit{Subject J} & \textit{Subject M} & \textit{Averaged} \\
\cmidrule(l){2-6}
  & NDT2    & $-0.0054 \pm 0.0013$ & $-0.0013 \pm 0.0009$ & $-0.0022 \pm 0.0003$ & $-0.0030 \pm 0.0021$ \\
  & UT+NDT2 & $\mathbf{0.1804 \pm 0.0285}$ & $\mathbf{0.2331 \pm 0.0177}$ & $\mathbf{0.2594 \pm 0.0217}$ & $\mathbf{0.2243 \pm 0.0389}$ \\
\cmidrule(lr){2-6}
  & NEDS    & $-0.0012 \pm 0.0062$ & $-0.0134 \pm 0.0048$ & $-0.0166 \pm 0.0053$ & $-0.0104 \pm 0.0077$ \\
  & UT+NEDS & $\mathbf{0.2727 \pm 0.0639}$ & $\mathbf{0.2431 \pm 0.0422}$ & $\mathbf{0.4061 \pm 0.0541}$ & $\mathbf{0.3073 \pm 0.0806}$ \\
\midrule
\multirow{3}{*}{\textbf{Encoding}}
  & \textit{Method}
  & \makecell[c]{\textit{RMSE mean isi}}
  & \makecell[c]{\textit{RMSE std isi}}
  & \makecell[c]{\textit{RMSE pairwise corr}}
  & \makecell[c]{\textit{$D_{KL}$ spike count}} \\
\cmidrule(l){2-6}
  & NEDS    & $0.0659 \pm 0.0021$ & $0.0830 \pm 0.0029$ & $0.0461 \pm 0.0053$ & $\mathbf{0.0507 \pm 0.0094}$ \\
  & UT+NEDS & $\mathbf{0.0289 \pm 0.0014}$ & $\mathbf{0.0203 \pm 0.0038}$ & $\mathbf{0.0270 \pm 0.0022}$ & $0.4933 \pm 0.0138$ \\
\bottomrule
\end{tabular}

\caption{\textbf{Zero-shot cross-session performance.} Decoding uses $R^2$ ($\uparrow$); encoding uses RMSE ($\downarrow$) and KL divergence ($\downarrow$). Results are reported as mean $\pm$ standard deviation over 5 independent runs. \textbf{Bold} denotes the best result.}
\label{tab:zero_shot}

\end{table*}

\begin{figure}[t]
    \centering

    \begin{subfigure}[t]{0.48\linewidth}
        \centering
        \includegraphics[width=\linewidth]{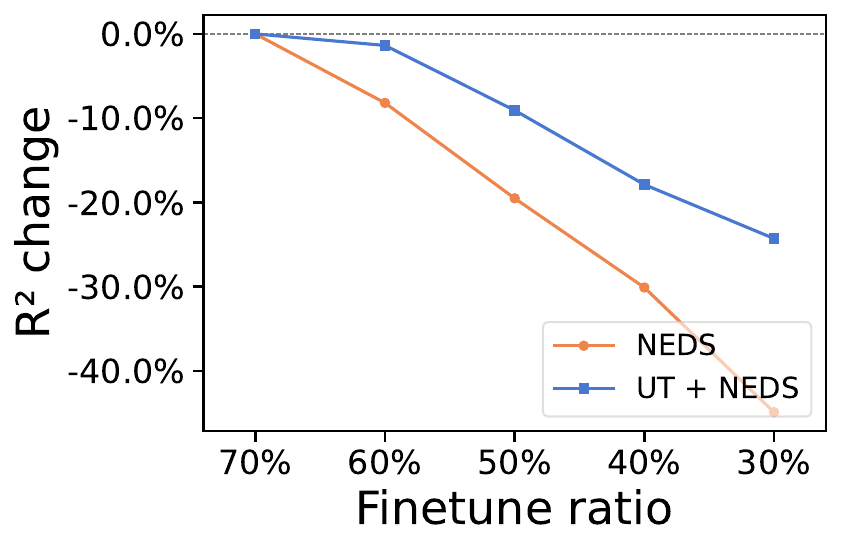}
        \caption{Decoding $R^2$ change }
    \end{subfigure}
    \hfill
    \begin{subfigure}[t]{0.48\linewidth}
        \centering
        \includegraphics[width=\linewidth]{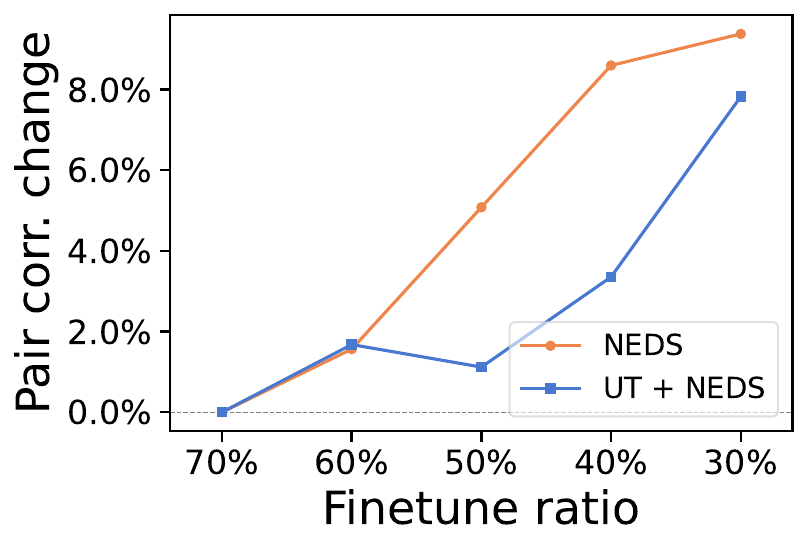}
        \caption{RMSE pair. corr. change }
    \end{subfigure}

    \caption{\textbf{Few-shot robustness under reduced calibration data.} Relative changes are shown for (a)~decoding $R^2$~($\uparrow$) and (b)~RMSE pairwise correlation ~($\downarrow$) as target-session fine-tuning data is reduced from 70\% to 30\%.}

    \label{fig:neds_fewshot_drop}
\end{figure}

\subsection{UT with Self-Supervised Foundation Models}
\label{sec:exp-backbone}

\begin{table*}[t]
\centering

\small
\setlength{\tabcolsep}{5pt}
\renewcommand{\arraystretch}{1.12}
\begin{tabular}{c l ccccc}
\toprule
\multirow{6}{*}{\makecell{\textbf{Decoding} \\ ($R^{2}$ $\uparrow$)}}
  & \textit{Method}
  & \textit{70\%} & \textit{60\%} & \textit{50\%} & \textit{40\%} & \textit{30\%} \\
\cmidrule(l){2-7}
  & NDT2    & $0.6775 \pm 0.0906$ & $0.6669 \pm 0.0750$ & $0.6473 \pm 0.0911$ & $0.6423 \pm 0.0584$ & $0.5918 \pm 0.1020$ \\
  & UT+NDT2 & $\mathbf{0.7197 \pm 0.0413}$ & $\mathbf{0.6814 \pm 0.0642}$ & $\mathbf{0.6668 \pm 0.0284}$ & $\mathbf{0.6470 \pm 0.0300}$ & $\mathbf{0.6462 \pm 0.0207}$ \\
\cmidrule(lr){2-7}
  & NEDS    & $0.6018 \pm 0.1351$ & $0.5525 \pm 0.1576$ & $0.4843 \pm 0.1969$ & $0.4206 \pm 0.1484$ & $0.3315 \pm 0.1651$ \\
  & UT+NEDS & $\mathbf{0.6931 \pm 0.0503}$ & $\mathbf{0.6836 \pm 0.0383}$ & $\mathbf{0.6302 \pm 0.0675}$ & $\mathbf{0.5691 \pm 0.0859}$ & $\mathbf{0.5247 \pm 0.0653}$ \\
\bottomrule
\end{tabular}

\caption{\textbf{Few-shot cross-session decoding performance}.
Decoding is evaluated by $R^2$~($\uparrow$) with target-session fine-tuning data reduced from 70\% to 30\%. Results are mean $\pm$ standard deviation over all evaluated sessions.
\textbf{Bold} denotes the best result.}
\label{tab:finetune_decoding}

\end{table*}

\begin{table}[t]
\centering

\small
\setlength{\tabcolsep}{2.5pt}
\renewcommand{\arraystretch}{1.0}
\begin{tabular}{llccccc}
\toprule
\textbf{Metric} & \textbf{Method}
& \textbf{70\%} & \textbf{60\%} & \textbf{50\%}
& \textbf{40\%} & \textbf{30\%} \\
\midrule
\multirow{2}{*}{\makecell[l]{RMSE\\mean isi}}
& NEDS
& 0.0503 & 0.0502 & 0.0519 & 0.0597 & 0.0594 \\
& UT+NEDS
& \textbf{0.0118} & \textbf{0.0121} & \textbf{0.0163}
& \textbf{0.0177} & \textbf{0.0216} \\
\addlinespace[1pt]
\cmidrule{2-7}
\addlinespace[1pt]
\multirow{2}{*}{\makecell[l]{RMSE\\std isi}}
& NEDS
& 0.0606 & 0.0659 & 0.0657 & 0.0689 & 0.0711 \\
& UT+NEDS
& \textbf{0.0103} & \textbf{0.0115} & \textbf{0.0138}
& \textbf{0.0169} & \textbf{0.0185} \\
\bottomrule
\end{tabular}

\caption{\textbf{Few-shot cross-session encoding performance.}
RMSE of mean isi and std isi under different fine-tuning ratios. Lower is better ($\downarrow$). \textbf{Bold} denotes the best result.}
\label{tab:finetune_encoding}
\end{table}

\textbf{NDT2 with UT, zero-shot/few-shot decoding.}
We first evaluate cross-session decoding with UT+NDT2. Under zero-shot transfer, NDT2 performs near chance ($R^2 = -0.0030$), whereas UT+NDT2 reaches a mean $R^2$ of $0.2243$ and $0.2594$ on Subject~M (Table~\ref{tab:zero_shot}). In few-shot fine-tuning (70\% to 30\% target data), UT+NDT2 consistently outperforms NDT2 across all ratios (4.27\% average and up to 9.19\% relative gain) and degrades less as calibration data decreases (10.21\% vs.\ 12.65\%; Table~\ref{tab:finetune_decoding}).

\textbf{NEDS with UT, zero-shot/few-shot decoding.}
We next test UT with NEDS. Under zero-shot transfer, NEDS remains near chance ($R^2 = -0.0104$), while UT+NEDS achieves a mean $R^2$ of $0.3073$ and reaches $0.4061$ on Subject~M (Table~\ref{tab:zero_shot}). In few-shot cross-session fine-tuning, UT+NEDS outperforms NEDS across all ratios (32.52\% average and up to \textbf{58.3\%} relative gain at 30\%; Table~\ref{tab:finetune_decoding}) and degrades more gracefully under reduced data (Figure~\ref{fig:neds_fewshot_drop}(a)). A similar pattern holds for few-shot cross-subject transfer (Supp.~Table~\ref{supp: tab_finetune_decoding}), where UT+NEDS yields an average relative gain of 40.6\%, drops less from 70\% to 30\% (44.97\% vs.\ 68.23\%), and retains stronger accuracy at the 30\% ratio ($R^2 = 0.2210$ vs.\ $0.0981$).

\textbf{NEDS with UT, zero-shot/few-shot encoding.}
Beyond decoding, UT+NEDS improves ISI and pairwise-correlation RMSE in zero-shot cross-session encoding, though NEDS achieves lower spike-count KL divergence (Table~\ref{tab:zero_shot}). Across few-shot cross-session ratios, UT+NEDS reduces ISI mean and standard-deviation RMSE by 71.0\% and 78.8\% on average (Table~\ref{tab:finetune_encoding}; complete metrics in Supp.~Table~\ref{supp: tab_finetune_encoding}). Similar gains appear in cross-subject transfer (55.1\% and 79.8\% reductions; Supp.~Table~\ref{supp: tab_finetune_encoding_crosssubject}), where spike-count KL divergence shifts in favor of UT+NEDS under larger cross-subject variability.

\begin{table}[t]
\centering
\small
\setlength{\tabcolsep}{5pt}
\begin{tabular}{llcc}
\toprule
\textbf{Model} & \textbf{Target data} & \textbf{Best $R^2$} & \textbf{Avg $R^2$} \\
\midrule
SPINT & None (zero-shot) & $-0.911$ & $-3.703$ \\
SPINT & Unlabeled calib. & $0.094$ & $0.021$ \\
UT+SPINT & None (zero-shot) & $\mathbf{0.210}$ & $\mathbf{0.047}$ \\
\bottomrule
\end{tabular}
\caption{\textbf{Zero-shot cross-session decoding comparison with SPINT.} We report best-session and average $R^2$ ($\uparrow$) across held-out sessions. \textbf{Bold} denotes the best result.}
\label{tab:spint_zeroshot}
\end{table}

\textbf{Comparison with session-agnostic front-end.}
To test whether UT's gains stem solely from removing session-indexed parameters, we compare against SPINT~\citep{le2026spint}, a permutation-invariant Transformer without session-specific embeddings, by replacing its unit tokenizer with frozen UT latents (UT+SPINT). As shown in Table~\ref{tab:spint_zeroshot}, SPINT fails in strict zero-shot transfer and reaches $0.094/0.021$ (best/average $R^2$) with unlabeled target calibration, whereas zero-shot UT+SPINT achieves $0.210/0.047$ without target data. Adaptation details and few-shot cross-session and cross-subject results are reported in Supp.~Section~S.14.

Across both backbones and both tasks, the consistent gains from replacing only the tokenizer while holding the backbone fixed indicate that the cross-condition stability of input representations is a limiting factor for cross-session transfer, rather than a byproduct of backbone capacity or data scale.


\section{Discussion and Conclusion}

The experiments above show that the tokenizer is a key bottleneck for cross-session neural transfer. When existing session-specific tokenizers are replaced with UT, zero-shot decoding improves from near-chance to meaningful levels across both backbones. UT removes this dependency with a condition-agnostic design that applies a shared map to each neuron without identity indexing and compresses population activity through a variational bottleneck. Theoretically, we prove permutation invariance and derive a finite-population bound on cross-condition token discrepancy. Empirically, UT recovers a stable latent manifold across sessions separated by over a year and enables zero-shot cross-session decoding with existing self-supervised backbones.

The present validation focuses on reconstruction-based foundation models, whose training objectives are compatible with UT’s losses. Whether the same tokenizer design benefits supervised foundation models, where training is driven directly by task labels rather than population reconstruction, remains to be determined. Extending UT to supervised and multi-task pretraining pipelines is a natural next step. 

Overall, these results highlight tokenizer design as an underexplored axis for neural foundation models, and provide a step toward reducing the recalibration burden in clinical BCI deployment.


\section*{Acknowledgments}
This work was supported by the Lingang Laboratory, Grant No.LGL-1987 and the National Natural Science Foundation of China (Grant No. 62606257).


\bibliography{main}



\clearpage
\setcounter{figure}{0}
\renewcommand{\thefigure}{S\arabic{figure}}

\setcounter{table}{0}
\renewcommand{\thetable}{S\arabic{table}}

\captionsetup[figure]{labelformat=default, name=Figure}

\section*{Supplementary Materials}

\subsection{Contents}

\begin{itemize}
    \item S.1 Proof of Proposition~\ref{prop:main}
    \item S.2 Tokenizer Design Comparison
    \item S.3 Datasets 
    \item S.4 Baselines and UT Integration
    \item S.5 Hyperparameters and computational resources
    \item S.6 Ablation Study
    \item S.7 Supplementary results on UT reconstruction
    \item S.8 Supplementary results on qualitative visualization for baseline methods
    \item S.9 Supplementary results on canonical correlation across neural modes
    \item S.10 Supplementary results on long-term manifold consistency for baseline methods
    
    \item S.11 Supplementary results on NEDS with UT on cross-subject few-shot decoding
    \item S.12 Supplementary results on NEDS with UT on cross-session few-shot encoding
    \item S.13 Supplementary results on NEDS with UT on cross-subject few-shot encoding
    \item S.14 Comparison with SPINT
\end{itemize}

\vspace{2em}
\subsection{S.1\hspace{1em}Proof of Proposition~\ref{prop:main}}
\label{app:proposition}

We condition on the full latent trajectory $z_{1:T}$ because the temporal encoder and the posterior-mean map may depend on multiple time bins. For condition $c$, write
\begin{equation}
    \begin{aligned}
        \tilde{\mathbf{h}}_i^{(c)}&=\phi_\theta(x_{i,\cdot}^{(c)}),\\
        \mathbf{H}^{(c)}&=\frac{1}{N_c}\sum_{i=1}^{N_c}\tilde{\mathbf{h}}_i^{(c)},\\
        \mathbf{Z}^{(c)}&=\rho(\mathbf{H}^{(c)}).
    \end{aligned}
\end{equation}
The comparison uses any joint distribution of the two recordings conditional on $z_{1:T}$. It does not require independence between conditions.

\paragraph{Permutation invariance.}
Let $\pi$ be any permutation of $\{1,\ldots,N_c\}$. Because the same map $\phi_\theta$ is applied separately to every neuron, permuting the input neurons permutes the feature collection in the same way. Average-pooling then gives
\begin{equation}
    \frac{1}{N_c}\sum_{i=1}^{N_c}
    \tilde{\mathbf{h}}_{\pi(i)}^{(c)}
    =
    \frac{1}{N_c}\sum_{i=1}^{N_c}
    \tilde{\mathbf{h}}_i^{(c)}
    =\mathbf{H}^{(c)}.
\end{equation}
Thus $\rho$ receives the same pooled feature, which gives
$\mathcal{T}(\pi\mathbf{X}^{(c)})=\mathcal{T}(\mathbf{X}^{(c)})$.

\paragraph{Finite-neuron conditional stability.}
For $k\in\{1,2\}$, abbreviate
$\mathbf{H}_k=\mathbf{H}^{(c_k)}$,
$\mathbf{Z}_k=\mathbf{Z}^{(c_k)}$, and
$\boldsymbol{\mu}_k=\mathbb{E}[\mathbf{H}_k\mid z_{1:T}]$.
The Lipschitz property of $\rho$ gives
\begin{equation}
    \|\mathbf{Z}_1-\mathbf{Z}_2\|_F
    \leq L_\rho\|\mathbf{H}_1-\mathbf{H}_2\|_F.
\end{equation}
Decompose the pooled-feature difference as
\begin{equation}
    \mathbf{H}_1-\mathbf{H}_2
    = (\mathbf{H}_1-\boldsymbol{\mu}_1)
    +(\boldsymbol{\mu}_1-\boldsymbol{\mu}_2)
    +(\boldsymbol{\mu}_2-\mathbf{H}_2).
\end{equation}
Applying the conditional Minkowski inequality in $L^2$ yields
\begin{align}
    &\left(
    \mathbb{E}\!\left[
    \|\mathbf{H}_1-\mathbf{H}_2\|_F^2
    \mid z_{1:T}\right]
    \right)^{1/2} \\
    &\qquad\leq
    \|\boldsymbol{\mu}_1-\boldsymbol{\mu}_2\|_F \\
    &\qquad\quad+\left(
    \mathbb{E}[\|\mathbf{H}_1-\boldsymbol{\mu}_1\|_F^2\mid z_{1:T}]
    \right)^{1/2} \\
    &\qquad\quad+\left(
    \mathbb{E}[\|\mathbf{H}_2-\boldsymbol{\mu}_2\|_F^2\mid z_{1:T}]
    \right)^{1/2} \\
    &\qquad=\Delta_{12}+S_{c_1}+S_{c_2}.
\end{align}
Combining these inequalities gives Equation~\eqref{eq:finite-neuron-bound}. The argument does not require independence among neurons or between recording conditions.

\paragraph{Independent-neuron specialization.}
Define
\begin{equation}
    \mathbf{m}_i^{(c)}=\mathbb{E}[\tilde{\mathbf{h}}_i^{(c)}\mid z_{1:T}],
    \qquad
    \boldsymbol{\xi}_i^{(c)}=\tilde{\mathbf{h}}_i^{(c)}-\mathbf{m}_i^{(c)}.
\end{equation}
Let the average conditional feature variance be
\begin{equation}
    \overline{V}_c
    :=\frac{1}{N_c}\sum_{i=1}^{N_c}
    \mathbb{E}[\|\boldsymbol{\xi}_i^{(c)}\|_F^2\mid z_{1:T}].
\end{equation}
If the features are conditionally independent within condition $c$, the centered cross terms vanish for $i\neq j$. Therefore,
\begin{align}
    S_c^2
    &=\mathbb{E}\!\left[
    \left\|\frac{1}{N_c}\sum_{i=1}^{N_c}
    \boldsymbol{\xi}_i^{(c)}\right\|_F^2
    \middle|z_{1:T}\right]\\
    &=\frac{1}{N_c^2}\sum_{i=1}^{N_c}
    \mathbb{E}[\|\boldsymbol{\xi}_i^{(c)}\|_F^2\mid z_{1:T}]
    =\frac{\overline{V}_c}{N_c}.
\end{align}
Substitution into Equation~\eqref{eq:finite-neuron-bound} gives
\begin{equation}
    \begin{aligned}
        &\left(
        \mathbb{E}[\|\mathbf{Z}_1-\mathbf{Z}_2\|_F^2\mid z_{1:T}]
        \right)^{1/2}\\
        &\qquad\leq
        L_\rho\left(
        \Delta_{12}
        +\sqrt{\frac{\overline{V}_{c_1}}{N_{c_1}}}
        +\sqrt{\frac{\overline{V}_{c_2}}{N_{c_2}}}
        \right).
    \end{aligned}
\end{equation}
Hence, if $\Delta_{12}=0$ and $\overline{V}_{c_1},\overline{V}_{c_2}$ are uniformly bounded, the conditional token discrepancy is
$O(N_{c_1}^{-1/2}+N_{c_2}^{-1/2})$.

\begin{table*}[hbt]
\centering

\small
\begin{tabular}{lcccc}
\toprule
Method & Session-agnostic & Variable $N$ & Zero-shot & Alignment-free \\
\midrule
LFADS / NEDS \cite{pandarinath2018inferring, zhang2025neural}  & \texttimes & \texttimes & \texttimes & \checkmark \\
POYO / POYO+ \cite{azabou2023unified, azabou2025multi}                  & \texttimes & \checkmark & \texttimes & \checkmark \\
NDT2 \cite{ye2023neural}                              & \texttimes & \texttimes & \texttimes & \checkmark \\
RAVE \cite{jude2022robust}                            & \texttimes & \texttimes & \texttimes & \texttimes \\
SPINT \cite{le2026spint} & \checkmark & \checkmark &  \texttimes &  \checkmark \\
\textbf{UT (Ours)}                             & \checkmark & \checkmark & \checkmark & \checkmark \\
\bottomrule
\end{tabular}

\caption{\textbf{Comparison of neural tokenizer designs}. \emph{Session-agnostic}: no parameters indexed by session. \emph{Zero-shot}: applicable to unseen sessions without any target-session data. \emph{Variable $N$}: handles arbitrary neuron counts natively.}
\label{supp: tab_tokenizer_comparison}

\end{table*}

\paragraph{Weakly dependent neurons.}
The general bound also covers neural correlations through $S_c$. In particular,
\begin{equation}\label{eq:dependent-aggregation}
    S_c^2
    =\frac{1}{N_c^2}
    \sum_{i=1}^{N_c}\sum_{j=1}^{N_c}
    \mathbb{E}\!\left[
    \langle\boldsymbol{\xi}_i^{(c)},
    \boldsymbol{\xi}_j^{(c)}\rangle_F
    \mid z_{1:T}\right].
\end{equation}
If a quantity $\widetilde{V}_c$ independent of $N_c$ satisfies
\begin{equation}
    \sum_{i=1}^{N_c}\sum_{j=1}^{N_c}
    \left|
    \mathbb{E}\!\left[
    \langle\boldsymbol{\xi}_i^{(c)},
    \boldsymbol{\xi}_j^{(c)}\rangle_F
    \mid z_{1:T}\right]
    \right|
    \leq N_c\widetilde{V}_c,
\end{equation}
then Equation~\eqref{eq:dependent-aggregation} implies
$S_c\leq\sqrt{\widetilde{V}_c/N_c}$, which gives the same $N_c^{-1/2}$ rate. Strong common correlations can keep $S_c$ nonzero as $N_c$ grows. The general bound remains valid, but it does not imply convergence in this case. This completes the proof. \hfill$\square$

\paragraph{Scope of the result.}
The term $\Delta_{12}$ is the difference between the two encoded population means at finite $N_{c_1}$ and $N_{c_2}$. A shared encoder preserves equality when the relevant conditional input distributions are equal. Parameter sharing alone does not make $\Delta_{12}$ zero. Conditioning on the same $z_{1:T}$ also requires a common latent coordinate system. This is a modeling assumption for cross-session comparisons and an additional assumption for cross-subject comparisons.

If $\Delta_{12}\to0$, $S_{c_1}\to0$, and $S_{c_2}\to0$ as both population sizes grow while $L_\rho$ remains bounded, Equation~\eqref{eq:finite-neuron-bound} gives conditional $L^2$ convergence and therefore convergence in probability. Asymptotic token agreement is a special case of the finite-neuron bound.

\paragraph{Downstream propagation.}
For completeness, if a downstream map $\mathcal{D}_\psi$ is $L_\psi$-Lipschitz on the relevant token domain, then
\begin{equation}
    \begin{aligned}
        &\left(
        \mathbb{E}\!\left[
        \|\mathcal{D}_\psi(\mathbf{Z}_1)
        -\mathcal{D}_\psi(\mathbf{Z}_2)\|_F^2
        \mid z_{1:T}\right]
        \right)^{1/2}\\
        &\qquad\leq
        L_\psi L_\rho
        (\Delta_{12}+S_{c_1}+S_{c_2}).
    \end{aligned}
\end{equation}
This bound describes sensitivity to token perturbations. It does not imply task accuracy or zero-shot performance.

\subsection{S.2\hspace{1em}Tokenizer Design Comparison}

Table~\ref{supp: tab_tokenizer_comparison} compares UT against existing neural tokenizer designs across four properties. Session-agnostic design requires no parameters indexed by session identity, enabling direct transfer to unseen sessions without any architectural modification. Variable $N$ means the tokenizer natively handles arbitrary neuron counts across sessions and subjects. Zero-shot applicability means the tokenizer can process unseen sessions without any target-session data. Alignment-free means no explicit cross-session registration or post-hoc alignment procedure is required.

As shown in Table~\ref{supp: tab_tokenizer_comparison}, all existing methods lack at least one of these properties. LFADS~\cite{pandarinath2018inferring} and NEDS~\cite{zhang2025neural} use session-specific input projections, fixing the neuron count and precluding zero-shot transfer. POYO~\cite{azabou2023unified} and POYO+~\cite{azabou2025multi} handle variable neuron counts through a token-based input representation, but remain session-indexed and cannot generalize zero-shot. NDT2~\cite{ye2023neural} shares the same limitations as LFADS and NEDS. RAVE~\cite{jude2022robust} additionally requires explicit cross-session alignment, making it the most constrained baseline. SPINT \cite{le2026spint} enables permutation-invariant processing of variable-size populations through context-dependent positional embeddings, but still requires target-session calibration and remains tied to a specific decoding task. UT is the only method satisfying all four properties.




\subsection{S.3\hspace{1em}Datasets}

We use the publicly available primate electrophysiology datasets from Perich and Miller~\cite{perich2017altered}, containing M1/PMd recordings from four macaques performing center-out and random-target reaching. The corpus includes 117 sessions and 11,557 recorded units, spanning up to three years. We use a 2-s trial window. Neural spikes within each window are binned into 20-ms intervals to obtain spike counts, which are rescaled by a factor of 2 before being fed into UT; no temporal smoothing is applied. For each bin, the behavioral target is the velocity at the bin center, which is used directly without scaling.

We adopt a strict domain-level split for all experiments. Monkey T is held out entirely during pretraining and used for downstream cross-subject transfer evaluation. For the remaining monkeys C, M, and J, the most recent two sessions of each subject are held out for cross-session evaluation. The cross-subject analysis in Table~\ref{tab:canon_corr} compares subject pairs among C, M, and J; held-out cross-subject transfer refers specifically to evaluation on Monkey T, which is entirely excluded from pretraining. Few-shot experiments use the same held-out sessions or held-out subject. We first reserve a fixed test set from each held-out domain; the reported fine-tuning ratios (70\% to 30\%) refer to nested subsets drawn from the remaining calibration pool, and all ratios are evaluated on the same held-out test trials. 

This protocol is stricter than the within-session trial split used in \citet{azabou2023unified} and \citet{ryoogeneralizable}, where training, validation, and test trials are interleaved within the same recording session. Our protocol evaluates strict cross-day or cross-subject generalization, and is used throughout all main-text and supplementary experiments.

\begin{table*}[htb]
\centering
\small
\renewcommand{\arraystretch}{1.2}
\begin{tabular}{lll}
\toprule
\textbf{Component} & \textbf{NDT2 / NEDS (Baseline)} & \textbf{UT+NDT2 / UT+NEDS} \\
\midrule
Read-in / stitchers & Per-session (sized to $N_c$) & Frozen UT + shared linear projection \\
Context embeddings & Session / subject (/ task) & Removed \\
Unseen-session interface & Untrained read-in \& session embedding & Shared; no new session parameters \\
Backbone, objectives, split \& training & Original & Identical \\
\bottomrule
\end{tabular}
\caption{\textbf{Comparison of backbone configurations with and without UT.} UT replaces only the condition-indexed interface of NDT2 and NEDS while keeping the Transformer backbone, training objectives, data split, and downstream training protocol identical.}
\label{supp:tab_backbone_protocol}
\end{table*}


\subsection{S.4\hspace{1em}Baselines and UT Integration}

\subsubsection{NDT2.}NDT2~\cite{ye2023neural} is a spatiotemporal Transformer pretrained with masked autoencoding on binned spiking activity from multiple sessions. It follows a ViT-style encoder-decoder architecture, where spatiotemporal patches serve as tokens. Each patch consists of spike counts from a subset of neurons over a time step, and is masked and reconstructed during pretraining using a Poisson negative log-likelihood loss. To handle data from multiple sessions with different neuron counts, NDT2 uses session-specific linear readin and readout layers, along with learned session-level context embeddings added to each token. After pretraining, the encoder is coupled with a lightweight decoder, and the resulting model is trained for downstream behavior prediction. NDT2's reliance on session-specific input projections fixes the neuron count at the tokenizer, which prevents direct zero-shot transfer to sessions with different electrode configurations.

\subsubsection{NEDS.}NEDS~\cite{zhang2025neural} is a multimodal Transformer that jointly models the conditional distributions between neural activity and behavior, supporting both encoding ($p(\text{neural} \mid \text{behavior})$) and decoding ($p(\text{behavior} \mid \text{neural})$) within a unified framework. It employs a multi-task-masking strategy, alternating among neural masking, behavioral masking, within-modality random masking, and cross-modal random masking during training. Modality-specific tokenizers convert spike counts and continuous behaviors into 20ms temporal tokens, which are augmented with temporal, modality, and session embeddings before being passed to a shared Transformer encoder. Separate linear decoders reconstruct each modality from the encoder output. To handle multi-session data, NEDS uses session-specific input projection matrices and session embeddings, which tie the input dimensionality to the neuron count of each recorded session. This session-indexed input mapping limits generalization to unseen sessions without additional adaptation.

\subsubsection{UT+backbone integration and comparison protocol.}
To ensure a controlled comparison between each baseline and its UT-equipped counterpart, we pretrain a single UT and keep it frozen across both NDT2 and NEDS. When integrating UT, we replace only the condition-indexed input and output interface: per-session read-ins or stitchers are replaced by the frozen UT followed by a shared linear projection, and session, subject, and task context embeddings are removed. All other components, including the Transformer backbone, pretraining objectives, data split, and downstream training or fine-tuning schedules, remain identical (Table~\ref{supp:tab_backbone_protocol}).

Under strict zero-shot evaluation on an unseen session, baseline NDT2 and NEDS instantiate untrained per-session read-in layers (sized to the unseen session's neuron count $N_c$) together with untrained session embeddings, which directly exposes the condition-indexed bottleneck that UT eliminates. Under few-shot evaluation (Table~\ref{tab:finetune_decoding}), target-session trials are used to train these baseline interface parameters, yet UT+NDT2 and UT+NEDS still outperform the baselines across every fine-tuning ratio (from 70\% down to 30\%).


\begin{table}[htb]
    \centering
    
    \small
    \begin{tabular}{lc}
    \toprule
    \textbf{Hyperparameter} & \textbf{Value} \\
    \midrule
    \multicolumn{2}{l}{\textit{Adaptive Neural Projector}} \\
    \quad Unified neuron dim       & 64 \\
    \quad Projection channels      & 32 \\
    \quad Residual blocks          & 2  \\
    \midrule
    \multicolumn{2}{l}{\textit{Universal Encoder / Generative Decoder}} \\
    \quad Base channels            & 64 \\
    \quad Channel multipliers      & {[1, 2, 2, 4]} \\
    \quad Residual blocks per stage & {[2, 2, 2, 2]} \\
    \quad Latent dim               & 16 \\
    \quad Dropout                  & 0.1 \\
    \midrule
    \multicolumn{2}{l}{\textit{Adaptive Neural Reconstructor}} \\
    \quad Residual blocks          & 2  \\
    \midrule
    \multicolumn{2}{l}{\textit{Behavior Decoder}} \\
    \quad Type                     & Linear \\
    \quad Layers     & 2  \\
    \bottomrule
    \end{tabular}
    \caption{\textbf{Hyperparameters of the Unified Tokenizer (UT).} Detailed settings of UT, values are kept fixed across all sessions and subjects. The Adaptive Neural Projector corresponds to the shared temporal encoder and symmetric aggregator described in the main text.}
    \label{supp:tab_hyperparams}
\end{table}

\begin{table}[ht]
    \centering
    
    \small
    \begin{tabular}{lc}
    \toprule
    \textbf{Hyperparameter} & \textbf{Value} \\
    \midrule
    Optimizer          & AdamW \\
    Batch size         & 64 \\
    Epochs             & 2000 \\
    Learning rate      & $2 \times 10^{-4}$ \\
    Weight decay       & 0.01 \\
    Warmup epochs      & 1 \\
    Gradient clip norm & 2.0 \\
    \bottomrule
    \end{tabular}
    \caption{\textbf{Training parameters}. Detailed settings of parameters for the UT training across downstream backbones.}
    \label{supp:tab_training}
\end{table}

\subsection{S.5\hspace{1em}Hyperparameters and computational resources}

\subsubsection{Hyperparameters.}
The full set of hyperparameters for the Unified Tokenizer (UT) is reported in Table~\ref{supp:tab_hyperparams}, and the training configuration is summarized in Table~\ref{supp:tab_training}. The architecture follows an encoder-decoder design with an adaptive neural projector at the input and an adaptive neural reconstructor at the output, which together accommodate variable neuron counts across sessions and subjects. We train UT with AdamW and a single warmup epoch, and we clip gradients to a maximum norm of 2.0 to stabilize early optimization.

\subsubsection{Computational resources.}
All experiments are carried out on NVIDIA A40 GPUs, each with 40~GB of memory. Training UT for 2000 epochs on 4 A40 GPUs takes approximately 14 hours. Once UT is trained, its latent space is frozen and reused across all downstream backbones, so each backbone only learns to map a fixed representation to the task output. This protocol isolates the effect of the tokenizer from that of the backbone, and ensures a fair comparison between baselines. All results report mean and standard deviation over 5 independent training runs with different random seeds. On the same 4 A40 GPUs, training NDT2 for 2000 epochs takes about 14 hours, and training NEDS for 2000 epochs takes about 13 hours.


\subsection{S.6\hspace{1em}Ablation Study}

\subsubsection{Ablation study on behavioral prediction loss.}

We evaluate how UT reconstruction performance changes without the lightweight linear readout that maps neural latents $Z_c$ to behavior. Using $R^2$ as the evaluation metric, Table~\ref{supp:tab_ablation_behavior} reports zero-shot reconstruction $R^2$ for UT on new sessions and new subjects. Without this behavioral prediction loss, UT reconstruction performance drops on both new sessions and new subjects. This result shows that the behavioral prediction loss improves zero-shot reconstruction quality, indicating that behavioral supervision helps UT learn more transferable latent representations.

\begin{table}[ht]
\centering

\setlength{\tabcolsep}{10pt}
\renewcommand{\arraystretch}{1.3}
\begin{tabular}{lcc}
\toprule
 & \textbf{New session} & \textbf{New subject} \\
\midrule
w/ $\mathcal{L}_{\text{behav}}$  (ours) & \textbf{0.7825} $\pm$ \textbf{0.002} & \textbf{0.7984} $\pm$ \textbf{0.004} \\
w/o $\mathcal{L}_{\text{behav}}$ & $0.6854 \pm 0.005$ & $0.7082 \pm 0.003$ \\
\bottomrule
\end{tabular}

\caption{\textbf{Ablation on the behavioral prediction loss}. Zero-shot reconstruction $R^2$ ($\uparrow$) for UT with and without the behavioral prediction loss $\mathcal{L}_{\text{behav}}$, evaluated on new sessions and new subjects. Results are mean $\pm$ standard deviation across all evaluated sessions. \textbf{Bold} denotes the best result per column.}
\label{supp:tab_ablation_behavior}

\end{table}

\subsubsection{Ablation study on pooling strategy.}

All main experiments use adaptive average pooling as the symmetric aggregation strategy analyzed in Proposition~\ref{prop:main}. Average-pooling is exactly invariant to neuron ordering, and its sensitivity to a finite recorded population is captured by the aggregation term $S_c$ rather than assumed away. Here we compare it with adaptive max pooling to evaluate the effect of different neuron-wise aggregation operators on UT reconstruction performance. As shown in Table~\ref{supp:tab_ablation_pooling}, adaptive max pooling performs substantially worse on both new sessions and new subjects. Average pooling thus provides a more effective population-level summary than max pooling under variable neuron counts.

\begin{table}[thb]
\centering

\setlength{\tabcolsep}{8pt}
\renewcommand{\arraystretch}{1.3}
\scalebox{0.9}{
    \begin{tabular}{lcc}
    \toprule
     & \textbf{New session} & \textbf{New subject} \\
    \midrule
    Adaptive Average (ours) & \textbf{0.7825} $\pm$ \textbf{0.002} & \textbf{0.7984} $\pm$ \textbf{0.004} \\
    Adaptive Max  & $0.5614 \pm 0.005$ & $0.4391 \pm 8e-4$ \\
    \bottomrule
    \end{tabular}
}

\caption{\textbf{Ablation on the pooling strategy.} Zero-shot reconstruction $R^2$ ($\uparrow$) for UT with different pooling strategies, evaluated on new sessions and new subjects. Results are mean $\pm$ standard deviation across all evaluated sessions. \textbf{Bold} denotes the best result per column.}
\label{supp:tab_ablation_pooling}
\end{table}







\clearpage
\newpage
\onecolumn

\subsection{S.7\hspace{1em}Supplementary results on UT reconstruction}

\subsubsection{UT reconstruction results.} 
\begin{figure*}[ht]
    \centering
    \includegraphics[width=0.98\linewidth]{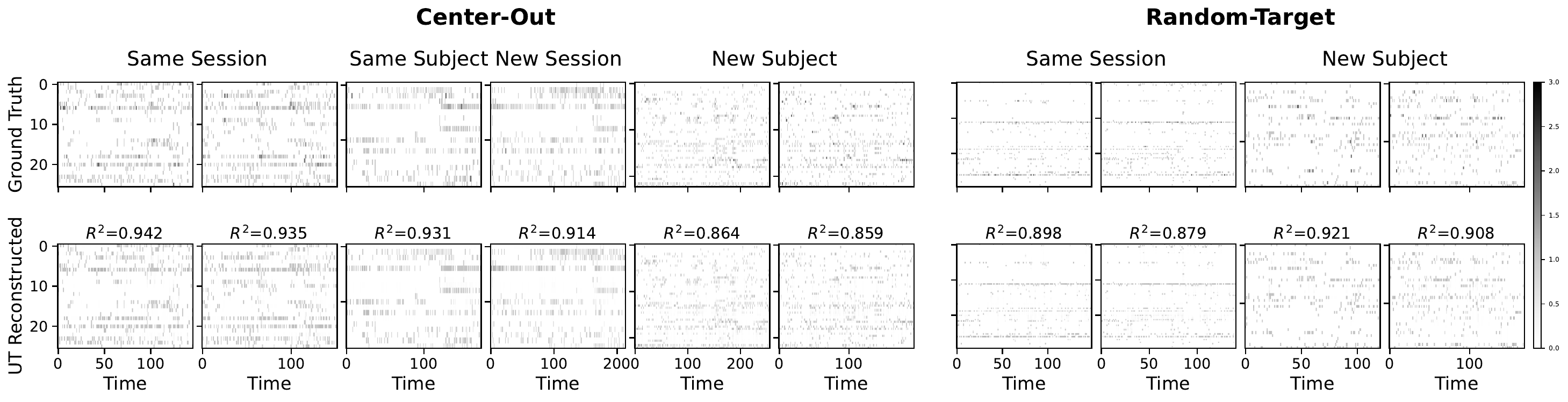}
    \caption{\textbf{Reconstruction results of the Unified Tokenizer across generalization settings.} Top row: ground truth spike counts. Bottom row: UT reconstructions. Each panel corresponds to one trial. UT preserves fine-grained temporal structure under distribution shift.}
    \label{supp: fig_rawVSrecon}
\end{figure*}

Figure~\ref{supp: fig_rawVSrecon} shows the reconstruction performance of the Unified Tokenizer on spikes. The top row shows ground truth spike counts, and the bottom row shows UT reconstructions, with each small panel corresponding to one trial. We present results for both the center-out task and the random-target task. For center-out, the same-session panel shows reconstruction on the training set, where the target and training data come from the same session. The same-subject-new-session panel shows UT's zero-shot generalization to an unseen session from a subject seen during training. The new-subject panel shows UT's zero-shot reconstruction on a subject never seen during training. UT produces qualitatively similar reconstructions across all three settings.

\subsubsection{Effectiveness of adaptive pooling.} 
\begin{figure}[ht]
    \centering
    \includegraphics[width=0.8\linewidth]{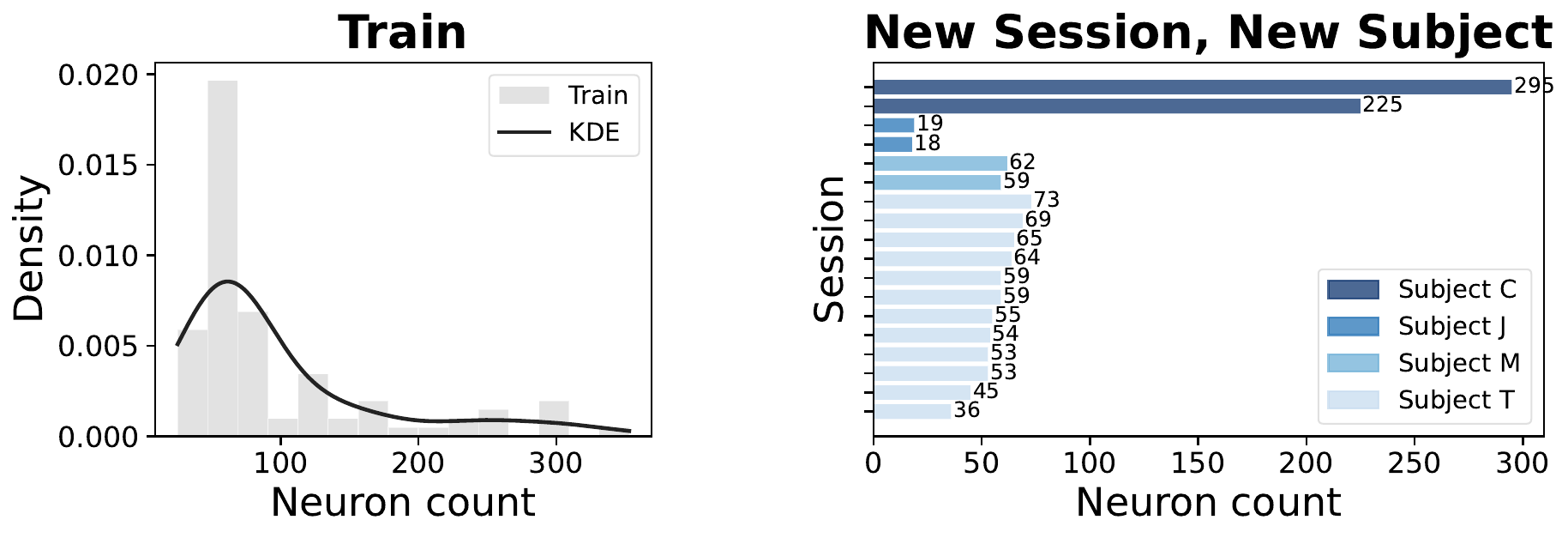}
    \caption{\textbf{Distribution of recorded units counts across sessions.} Left: training sessions. Right: held-out sessions from subjects C, J, and M, together with the held-out subject T. UT's adaptive pooling handles this variability and supports robust reconstruction regardless of input dimensionality.}
    \label{supp: fig_neuron_count_dist}
\end{figure}

Figure~\ref{supp: fig_neuron_count_dist} reports the distribution of neuron counts across all sessions. The top panel shows the channel count distribution for training sessions, which spans a wide range from 30 to 350 channels. The bottom panel shows the distribution for all held-out sessions, where the two new sessions from subject J have as few as 18 channels, subject C reaches up to 295 channels, and the per-session channel counts for unseen subject T also vary substantially. Despite this large variation, UT's adaptive pooling produces a fixed-size representation without discarding or padding neurons.

\clearpage
\newpage

\subsection{S.8\hspace{1em}Supplementary results on qualitative visualization for baseline methods}

As a qualitative complement to the token-geometry visualization in Figure~\ref{fig: tok_vis}(b), we examine whether the original encoders of NDT2 and NEDS can produce a shared latent geometry across recording conditions. We pool latent representations extracted from different conditions and project them into a three-dimensional PCA space using the same visualization protocol as in the main text. Each color denotes a distinct recording condition, including training sessions, held-out sessions, and held-out subjects where applicable.

\begin{figure*}[hbt]
    \centering

    \begin{subfigure}[t]{0.8\linewidth}
        \centering
        \includegraphics[width=\linewidth]{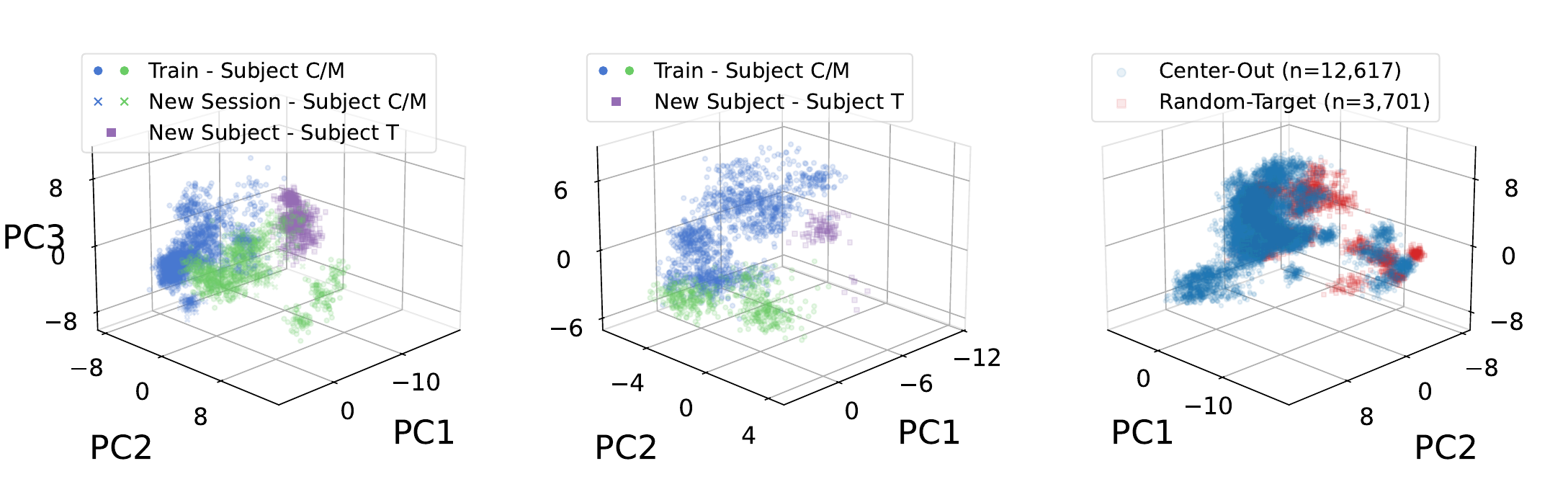}
        \caption{PCA projections of NDT2 latents}
    \end{subfigure}

    \vspace{0.8em}

    \begin{subfigure}[t]{0.8\linewidth}
        \centering
        \includegraphics[width=\linewidth]{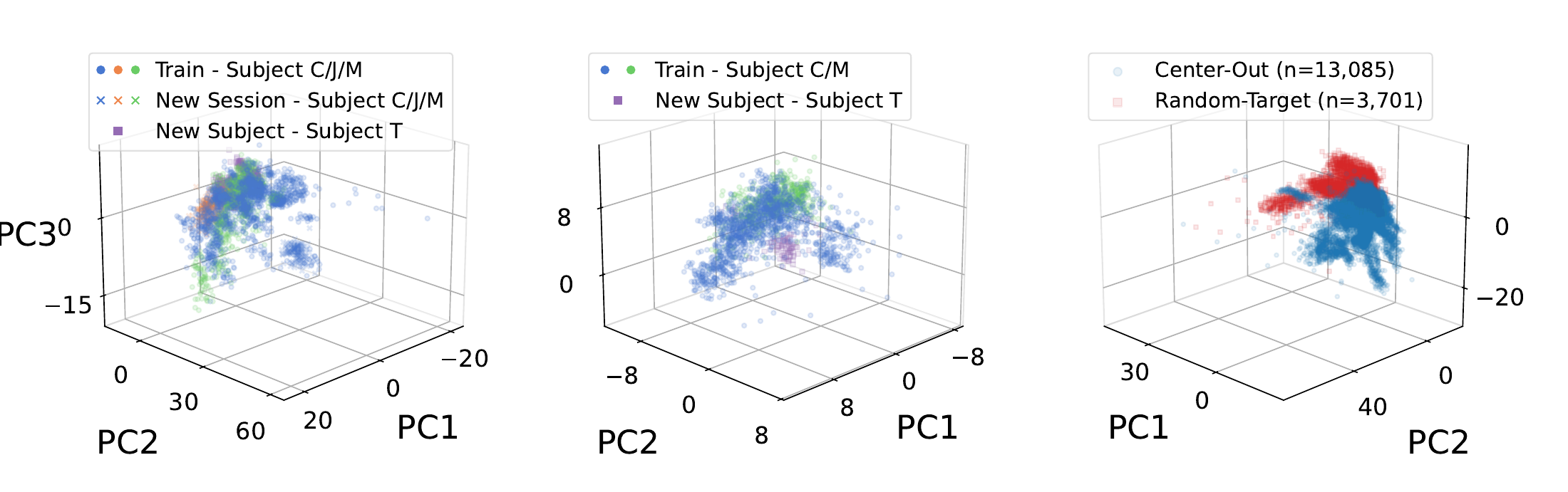}
        \caption{PCA projections of NEDS latents}
    \end{subfigure}

    \caption{\textbf{PCA of baseline latents across recording conditions.} PCA projections for (a) NDT2 latents and (b) NEDS latents. Each color denotes a distinct recording condition. NDT2 and NEDS latents remain condition-dependent and do not form the shared geometry observed for UT in Figure~\ref{fig: tok_vis}(b).}
    \label{supp: fig_baseline_pca}
\end{figure*}

Figure~\ref{supp: fig_baseline_pca} shows that both NDT2 and NEDS produce condition-dependent latent geometries, where projected latents from different recording conditions occupy separated or only weakly overlapping regions. This contrasts with UT, whose latents overlap across sessions and subjects in Figure~\ref{fig: tok_vis}(b). These qualitative results are consistent with the canonical-correlation analysis in the main text.

\clearpage
\newpage

\subsection{S.9\hspace{1em}Supplementary results on canonical correlation across neural modes}

\subsubsection{Canonical correlation under cross-session and cross-subject contexts.} 
\begin{figure}[ht]
    \centering

    \begin{subfigure}[b]{0.35\linewidth}
        \centering
        \includegraphics[width=0.8\linewidth]{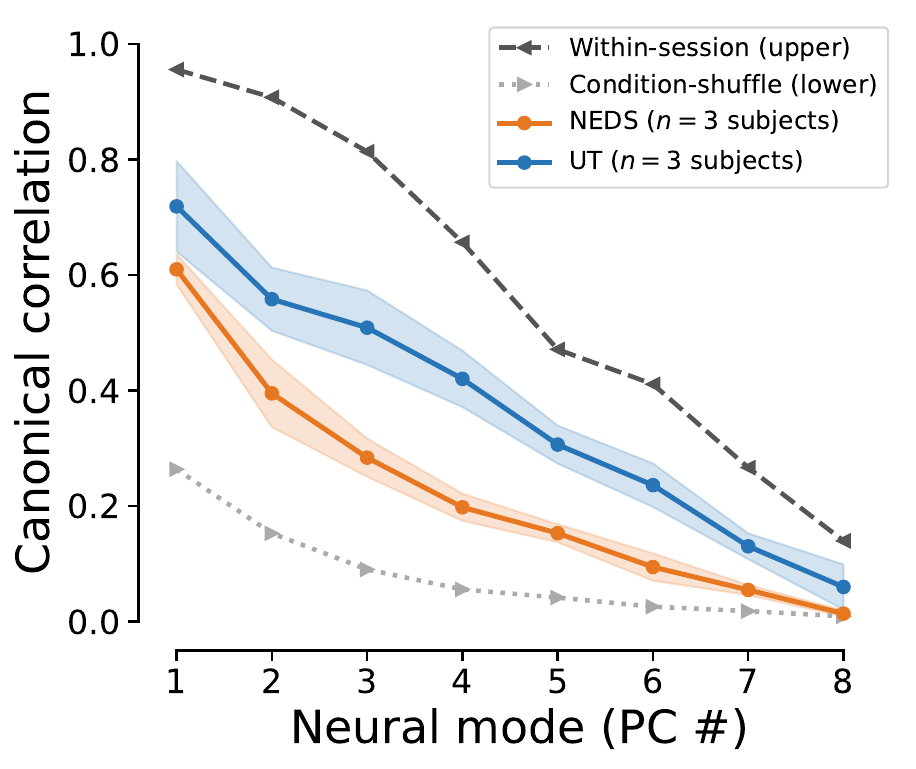}
        \caption{Cross-session}
    \end{subfigure}
    \hspace{2mm}
    \begin{subfigure}[b]{0.35\linewidth}
        \centering
        \includegraphics[width=0.8\linewidth]{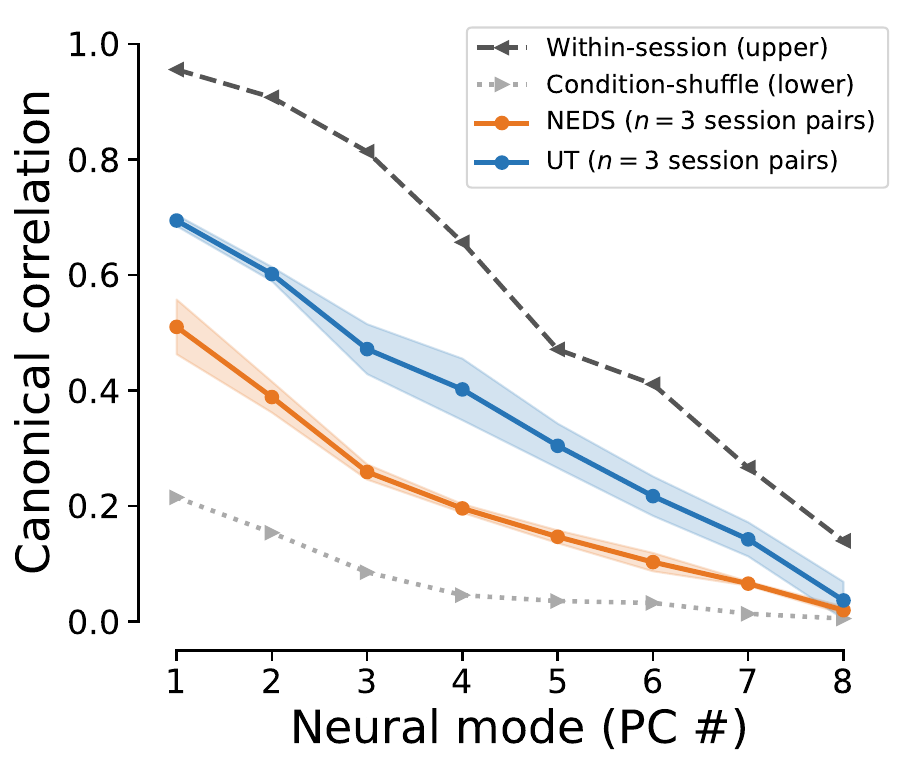}
        \caption{Cross-subject}
    \end{subfigure}

    \caption{\textbf{Canonical correlation across neural modes.} Canonical correlation under cross-session (left) and cross-subject (right) contexts. Shaded regions indicate standard deviation. Dashed lines indicate the lower and upper bounds estimated from condition-shuffled and within-session same-condition trials, respectively.}
    \label{supp: fig_cc_vary_with_comps}
\end{figure}

The main text reports the first (largest) canonical correlation coefficient for each direction-matched session pair for each subject. As a supplement, Figure~\ref{supp: fig_cc_vary_with_comps} shows how canonical correlation varies across the first 1 to 8 neural modes, under both cross-session and cross-subject contexts. 

Following the statistical approach of \citet{safaie2023preserved}, we construct control baselines corresponding to the lower and upper bounds of the CC results. The lower bound is computed by shuffling all conditions and averaging the CC between the training session and the new session over condition-shuffled trials. In the center-out task, condition refers to the eight cursor direction labels. The upper bound is computed by averaging the CC between trials of the same condition within a session. Consistent with \citet{safaie2023preserved}, CC decreases as more neural modes are included, while UT remains consistently higher than NEDS across all modes in both cross-session and cross-subject settings.

\clearpage
\newpage

\subsection{S.10\hspace{1em}Supplementary results on long-term manifold consistency for baseline methods}

\subsubsection{NDT2 and NEDS latent representations of the same session pair.} 
\begin{figure*}[ht]
    \centering

    \begin{subfigure}[t]{0.45\linewidth}
        \centering
        \includegraphics[width=\linewidth]{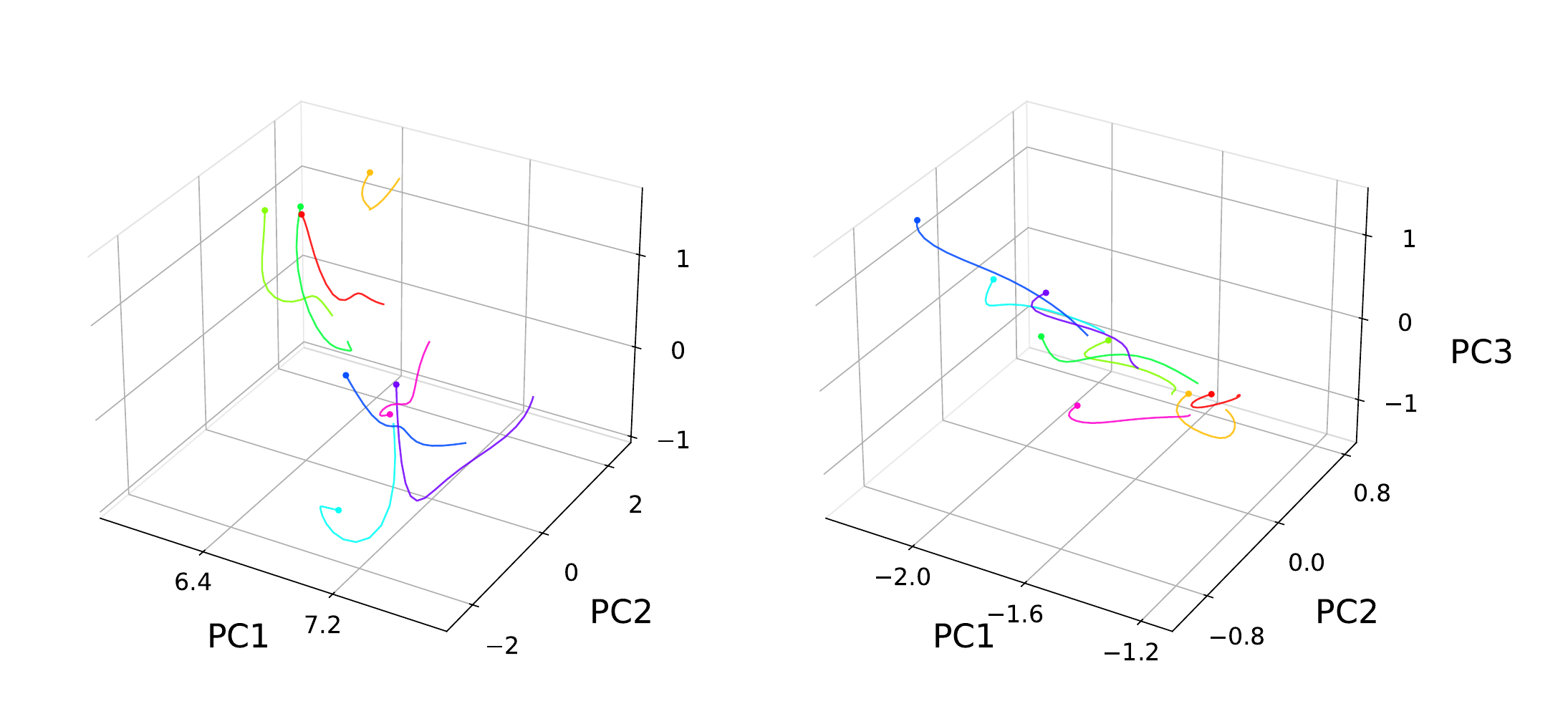}
        \caption{PCA projections of NDT2 latents}
    \end{subfigure}
    \hfill
    \begin{subfigure}[t]{0.45\linewidth}
        \centering
        \includegraphics[width=\linewidth]{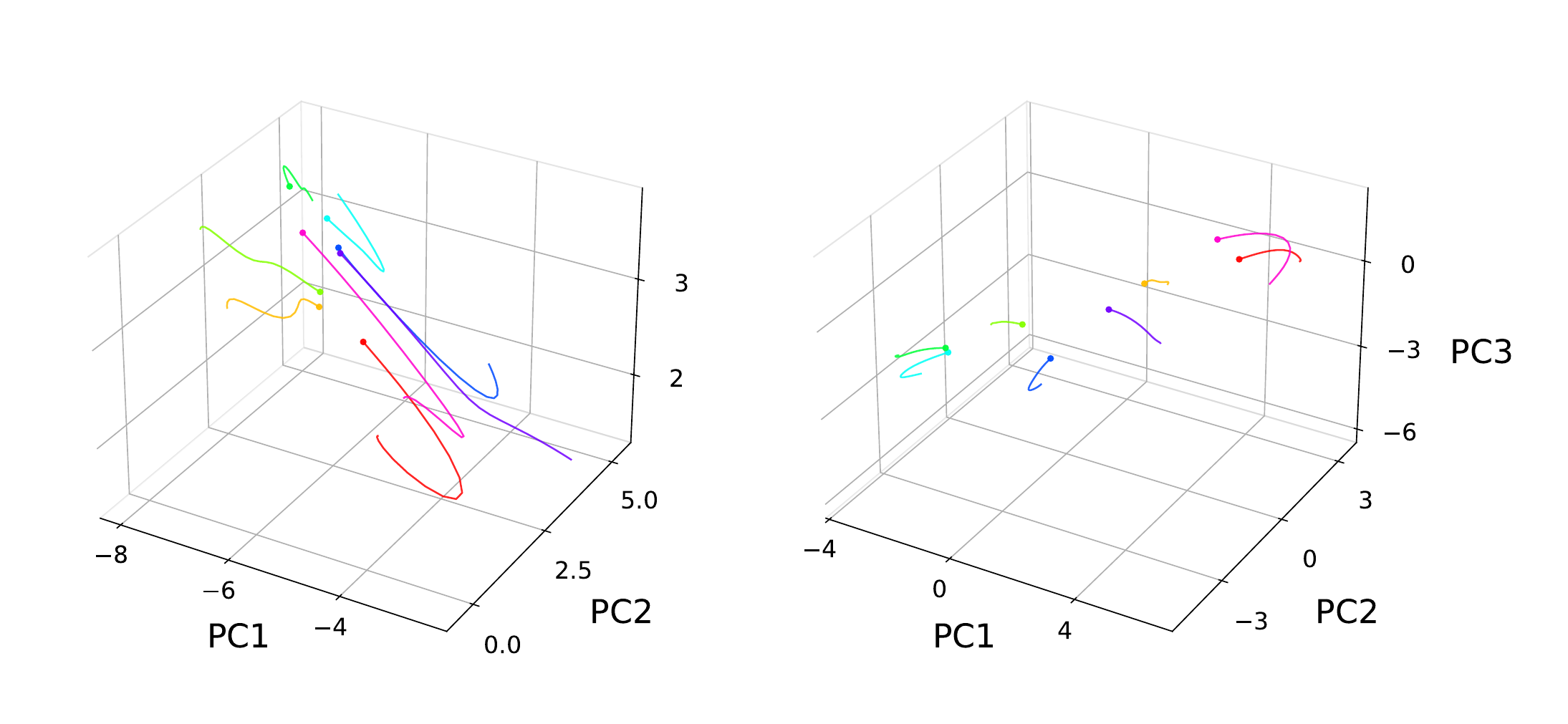}
        \caption{PCA projections of NEDS latents}
    \end{subfigure}

    \caption{\textbf{Long-term manifold consistency for baseline methods.} PCA projections are shown for (a) NDT2 and (b) NEDS latents from the same two center-out sessions as in the main text; colors denote reach directions. Neither NDT2 nor NEDS recovers a shared manifold across the two sessions, unlike UT, indicating weaker cross-session consistency.}
    \label{supp:fig_baseline_manifold}
\end{figure*}

The main text shows that for a given session pair, UT recovers latent representations with a consistent manifold structure, despite strong firing-rate drift. Here, we provide the corresponding visualization for NDT2 and NEDS on the same session pair. As shown in Figure~\ref{supp:fig_baseline_manifold}, NDT2 and NEDS fail to extract a consistent manifold representation across the two sessions. This result indicates that UT achieves stronger cross-session consistency than NDT2 and NEDS in recovering a shared manifold.

\clearpage
\newpage
\subsection{S.11\hspace{1em}Supplementary results on NEDS with UT on cross-subject few-shot decoding}

In addition to the cross-session results, we present the cross-subject few-shot decoding performance of UT. Specifically, we test UT integrated with NEDS on kinematic decoding for a novel monkey subject (Monkey T). Following the same setting as cross-session fine-tuning, we use a limited fraction of labeled target-subject data, ranging from 70\% to 30\%, and report $R^2$ on the held-out target set in Table~\ref{supp: tab_finetune_decoding}.

\begin{table*}[ht]
\centering

\setlength{\tabcolsep}{10pt}
\renewcommand{\arraystretch}{1.3}
\begin{tabular}{l l ccccc}
\toprule
\multicolumn{2}{l}{}
  & \textbf{70\%} & \textbf{60\%} & \textbf{50\%} & \textbf{40\%} & \textbf{30\%} \\
\midrule
\multirow{2}{*}{\makecell[l]{\textbf{Decoding}\\($R^{2}$ $\uparrow$)}}
  & NEDS & $0.3088$ & $\mathbf{0.4175}$ & $0.2640$ & $0.2277$ & $0.0981$ \\
  & UT+NEDS & $\mathbf{0.4016}$ & $0.3903$ & $\mathbf{0.3487}$ & $\mathbf{0.2782}$ & $\mathbf{0.2210}$ \\
\bottomrule
\end{tabular}
\caption{\textbf{Few-shot cross-subject decoding performance}.
Decoding is evaluated by $R^2$~($\uparrow$) with target-subject fine-tuning data reduced from 70\% to 30\%.
\textbf{Bold} denotes the best result.}
\label{supp: tab_finetune_decoding}
\end{table*}

As shown in the table, adding UT to NEDS improves performance across almost all data ratios. Notably, when the fine-tuning ratio drops to 30\%, NEDS achieves only $R^2=0.0981$ on the new subject, while UT+NEDS maintains an $R^2$ of 0.2210. This result shows that even under larger cross-subject variability, the stable latent manifold recovered by UT continues to benefit kinematic decoding, indicating robust adaptation under limited data.


\newpage
\clearpage

\subsection{S.12\hspace{1em}Supplementary results on NEDS with UT on cross-session few-shot encoding}

Due to space constraints, the main text reports only single-neuron-level metrics for few-shot cross-session encoding, including RMSE of the ISI mean and standard deviation. Here, we provide the full set of encoding metrics and examine how they vary as the fine-tuning ratio decreases from 70\% to 30\%. The results are summarized in Table~\ref{supp: tab_finetune_encoding}.

\begin{table*}[ht]
\centering

\setlength{\tabcolsep}{8pt}
\renewcommand{\arraystretch}{1.3}
\begin{tabular}{l l l ccccc}
\toprule
\multicolumn{3}{l}{}
  & \textbf{70\%} & \textbf{60\%} & \textbf{50\%} & \textbf{40\%} & \textbf{30\%} \\
\midrule
\multirow{8}{*}{\textbf{Encoding}}
  & \multirow{2}{*}{\makecell[l]{RMSE mean isi\\($\downarrow$)}}
    & NEDS    & $0.0503$ & $0.0502$ & $0.0519$ & $0.0597$ & $0.0594$ \\
  & & UT+NEDS & $\mathbf{0.0118}$ & $\mathbf{0.0121}$ & $\mathbf{0.0163}$ & $\mathbf{0.0177}$ & $\mathbf{0.0216}$ \\
\cmidrule(l){2-8}
  & \multirow{2}{*}{\makecell[l]{RMSE std isi\\($\downarrow$)}}
    & NEDS    & $0.0606$ & $0.0659$ & $0.0657$ & $0.0689$ & $0.0711$ \\
  & & UT+NEDS & $\mathbf{0.0103}$ & $\mathbf{0.0115}$ & $\mathbf{0.0138}$ & $\mathbf{0.0169}$ & $\mathbf{0.0185}$ \\
\cmidrule(l){2-8}
  & \multirow{2}{*}{\makecell[l]{RMSE pairwise corr\\($\downarrow$)}}
    & NEDS    & $0.0256$ & $0.0260$ & $0.0269$ & $0.0278$ & $0.0280$ \\
  & & UT+NEDS & $\mathbf{0.0179}$ & $\mathbf{0.0182}$ & $\mathbf{0.0181}$ & $\mathbf{0.0185}$ & $\mathbf{0.0193}$ \\
\cmidrule(l){2-8}
  & \multirow{2}{*}{\makecell[l]{$D_{KL}$ spike count\\($\downarrow$)}}
    & NEDS    & $\mathbf{0.0167}$ & $\mathbf{0.0164}$ & $\mathbf{0.0291}$ & $\mathbf{0.0294}$ & $\mathbf{0.0333}$ \\
  & & UT+NEDS & $0.2104$ & $0.2377$ & $0.2938$ & $0.3111$ & $0.3832$ \\
\bottomrule
\end{tabular}

\caption{\textbf{Few-shot cross-session encoding performance.} Encoding is evaluated by RMSE and KL divergence ($\downarrow$) with target-session fine-tuning data reduced from 70\% to 30\%. \textbf{Bold} denotes the best result.}
\label{supp: tab_finetune_encoding}
\end{table*}

Table~\ref{supp: tab_finetune_encoding} shows that integrating UT consistently improves single-neuron-level neural reconstruction. Across all fine-tuning ratios, UT+NEDS achieves error reductions, improving the RMSE of the ISI mean and ISI standard deviation by 71.0\% and 78.8\% on average, respectively. These gains persist in the lowest-data regimes (40\%--30\%), where performance degrades more gradually than NEDS as the amount of target-session supervision decreases. UT also yields consistent improvement in population-level coordination, achieving lower RMSE on pairwise correlation estimates, which indicates a better match to shared neural variability beyond single-unit statistics. By contrast, KL divergence over spike-count distributions does not improve in the cross-session setting. This suggests that matching the full firing-rate distribution may rely more on session-specific marginals, such as baseline rate, gain, and sparsity. NEDS retains such session-dependent components and is therefore better positioned to fit firing-rate distributions.


\clearpage
\newpage
\subsection{S.13\hspace{1em}Supplementary results on NEDS with UT on cross-subject few-shot encoding}

In addition to cross-subject decoding, we evaluate the fine-tuning performance of UT integrated with NEDS on neural encoding in the cross-subject setting. Using the same range of training data ratios from 70\% to 30\%, we report both single-neuron and population-level metrics in Table~\ref{supp: tab_finetune_encoding_crosssubject}.

\begin{table*}[ht]
\centering

\setlength{\tabcolsep}{8pt}
\renewcommand{\arraystretch}{1.3}
\begin{tabular}{l l l ccccc}
\toprule
\multicolumn{3}{l}{}
  & \textbf{70\%} & \textbf{60\%} & \textbf{50\%} & \textbf{40\%} & \textbf{30\%} \\
\midrule
\multirow{8}{*}{\textbf{Encoding}}
  & \multirow{2}{*}{\makecell[l]{RMSE mean isi\\($\downarrow$)}}
    & NEDS    & $0.0352$ & $0.0377$ & $0.0401$ & $0.0419$ & $0.0437$ \\
  & & UT+NEDS & $\mathbf{0.0148}$ & $\mathbf{0.0151}$ & $\mathbf{0.0179}$ & $\mathbf{0.0195}$ & $\mathbf{0.0223}$ \\
\cmidrule(l){2-8}
  & \multirow{2}{*}{\makecell[l]{RMSE std isi\\($\downarrow$)}}
    & NEDS    & $0.0691$ & $0.0728$ & $0.0733$ & $0.0752$ & $0.0804$ \\
  & & UT+NEDS & $\mathbf{0.0112}$ & $\mathbf{0.0138}$ & $\mathbf{0.0156}$ & $\mathbf{0.0161}$ & $\mathbf{0.0187}$ \\
\cmidrule(l){2-8}
  & \multirow{2}{*}{\makecell[l]{RMSE pairwise corr\\($\downarrow$)}}
    & NEDS    & $0.0309$ & $0.0297$ & $0.0314$ & $0.0313$ & $0.0324$ \\
  & & UT+NEDS & $\mathbf{0.0284}$ & $\mathbf{0.0290}$ & $\mathbf{0.0293}$ & $\mathbf{0.0307}$ & $\mathbf{0.0318}$ \\
\cmidrule(l){2-8}
  & \multirow{2}{*}{\makecell[l]{$D_{KL}$ spike count\\($\downarrow$)}}
    & NEDS    & $\mathbf{0.3376}$ & $0.3645$ & $0.3986$ & $0.4379$ & $0.4833$ \\
  & & UT+NEDS & $0.3412$ & $\mathbf{0.3601}$ & $\mathbf{0.3778}$ & $\mathbf{0.4153}$ & $\mathbf{0.4439}$ \\
\bottomrule
\end{tabular}

\caption{\textbf{Few-shot cross-subject encoding performance.} Encoding is evaluated by RMSE and KL divergence ($\downarrow$) with target-subject fine-tuning data reduced from 70\% to 30\%. \textbf{Bold} denotes the best result.}
\label{supp: tab_finetune_encoding_crosssubject}
\end{table*}

UT improves encoding performance on nearly every metric in the cross-subject setting. Notably, KL divergence shows a setting-dependent pattern in which NEDS outperforms UT+NEDS in the cross-session setting but becomes comparable or slightly worse under cross-subject adaptation. This suggests that cross-session KL is strongly affected by session-specific firing-rate marginals, such as baseline rate, gain, and sparsity, which NEDS can capture through its session-dependent components. Under cross-subject variability, however, the dominant mismatch shifts toward larger changes in latent population structure, where such session-dependent components transfer less reliably. UT mitigates this shift by extracting tokens that remain stable across conditions, thereby improving KL divergence under limited target-subject data.

UT improves backbone performance on nearly every metric across tasks and yields higher data efficiency.

\clearpage
\subsection{S.14\hspace{1em}Comparison with SPINT}
\label{supp:sec_spint}

To evaluate whether UT also benefits a session-agnostic, permutation-invariant backbone, we compare SPINT~\cite{le2026spint} against UT+SPINT on the same data split used for NEDS and NDT2 (the two most recent sessions of subjects C, J, and M for cross-session evaluation, and held-out Monkey~T for cross-subject evaluation).

\paragraph{SPINT baseline and UT+SPINT adaptation.}
Original SPINT treats each neuron's sliding window of firing rates ($\mathbf{X} \in \mathbb{R}^{B \times W \times N}$, with $W=50$ corresponding to 1~s) as an unordered spatial token. A context-dependent identity encoder infers per-neuron functional embeddings from unlabeled calibration trials and adds them to the corresponding neural features; a per-neuron window projection ($W \to H$) maps each unit's temporal window to the Transformer hidden dimension (with dynamic channel dropout during training); and a cross-attention decoder uses learned behavior queries to predict 2D cursor velocity at the final time step through a linear readout head.

To construct UT+SPINT while keeping the decoding backbone unchanged, we replace SPINT's unit-level front-end with frozen 16-dimensional UT latents $\mathbf{Z} \in \mathbb{R}^{B \times W \times 16}$ extracted over the exact same sliding windows. Table~\ref{supp:tab_spint_arch} summarizes all architectural modifications. Because UT latents represent population activity rather than individual units, we remove the context-dependent identity encoder and calibration inputs, dynamic channel dropout, and the per-neuron window projection. In UT+SPINT, the input tokens correspond to $W$ ordered time steps rather than unordered neurons. We therefore apply a shared linear projection ($\mathbb{R}^{16} \to \mathbb{R}^{H}$) at each time step and add learnable temporal positional embeddings ($\mathbb{R}^{1 \times W \times H}$) to preserve temporal order, while parameterizing the behavior queries directly in $\mathbb{R}^{1 \times C \times H}$. The cross-attention Transformer layers, linear readout head, last-step decoding objective, and all training hyperparameters (Adam, learning rate $10^{-5}$, batch size 32, 50 epochs) remain identical to SPINT.

\begin{table*}[ht]
\centering
\small
\setlength{\tabcolsep}{6pt}
\renewcommand{\arraystretch}{1.15}
\begin{tabular}{>{\raggedright\arraybackslash}p{0.20\textwidth} >{\raggedright\arraybackslash}p{0.35\textwidth} >{\raggedright\arraybackslash}p{0.35\textwidth}}
\toprule
\textbf{Component} & \textbf{SPINT (Baseline)} & \textbf{UT+SPINT} \\
\midrule
Input representation & Raw firing-rate window ($B \times W \times N$) & Frozen UT latent window ($B \times W \times 16$) \\
Neuron identity / calibration & Context-dependent identity encoder on calibration trials & Removed (no calibration input required) \\
Input tokenization & Per-neuron window projection ($W \to H$) + channel dropout & Shared linear projection ($16 \to H$) + temporal pos.\ emb.\ ($1 \times W \times H$) \\
Behavior queries & Mapped through the per-neuron input projection & Direct learnable parameter ($1 \times C \times H$) \\
Decoder \& training & Cross-attention Transformer, readout head, Adam (lr $10^{-5}$, 50 ep.) & Identical \\
\bottomrule
\end{tabular}
\caption{\textbf{Architectural comparison between SPINT and UT+SPINT.} UT+SPINT replaces SPINT's unit-level identification and calibration front-end with frozen UT latents while keeping the cross-attention decoder, readout head, and training hyperparameters unchanged.}
\label{supp:tab_spint_arch}
\end{table*}

\paragraph{Zero-shot and few-shot evaluation protocol.}
Both models are trained on the same training sessions and trials, and evaluated at identical time points across 3 random seeds. In the zero-shot setting (Table~\ref{tab:spint_zeroshot}), we report two variants for SPINT: strict zero-shot (setting the identity-encoder output to zero when no target calibration trials are available) and unlabeled self-calibration (using the target test trials themselves as unlabeled calibration input). UT+SPINT is evaluated directly without any target-condition input. In the few-shot setting ($K \in \{1, 5, 10, 50\}$ trials), each model follows its native adaptation mechanism on the same target-condition splits: SPINT uses $K$ unlabeled target trials for calibration (inferring neuron embeddings with frozen weights), whereas UT+SPINT fine-tunes its decoder parameters on $K$ labeled target trials (learning rate $10^{-5}$, 50 epochs). Table~\ref{supp:tab_spint_fewshot} reports mean $\pm$ standard deviation of decoding $R^2$ on the held-out evaluation trials.

\begin{table*}[ht]
\centering
\setlength{\tabcolsep}{8pt}
\renewcommand{\arraystretch}{1.2}
\begin{tabular}{c cc cc}
\toprule
\multirow{2}{*}{$K$ (trials)}
  & \multicolumn{2}{c}{\textbf{Cross-session ($R^2$ $\uparrow$)}}
  & \multicolumn{2}{c}{\textbf{Cross-subject ($R^2$ $\uparrow$)}} \\
\cmidrule(lr){2-3} \cmidrule(lr){4-5}
  & SPINT & UT+SPINT & SPINT & UT+SPINT \\
\midrule
1  & $-0.0206 \pm 0.0149$ & $\mathbf{0.0482 \pm 0.0074}$ & $\mathbf{-0.0146 \pm 0.0053}$ & $-0.0863 \pm 0.0074$ \\
5  & $\mathbf{0.2737 \pm 0.0156}$ & $0.1859 \pm 0.0041$ & $-0.0340 \pm 0.0081$ & $\mathbf{0.0064 \pm 0.0053}$ \\
10 & $\mathbf{0.3645 \pm 0.0272}$ & $0.2929 \pm 0.0048$ & $-0.0205 \pm 0.0078$ & $\mathbf{0.0992 \pm 0.0074}$ \\
50 & $0.4871 \pm 0.0185$ & $\mathbf{0.4993 \pm 0.0028}$ & $-0.0197 \pm 0.0112$ & $\mathbf{0.3051 \pm 0.0026}$ \\
\bottomrule
\end{tabular}
\caption{\textbf{Few-shot cross-session and cross-subject decoding comparison with SPINT.} Models are calibrated or fine-tuned using $K$ trials from the target condition. Results are reported as mean $\pm$ standard deviation of decoding $R^2$ ($\uparrow$). \textbf{Bold} denotes the better result in each setting.}
\label{supp:tab_spint_fewshot}
\end{table*}

In the cross-session setting, UT+SPINT outperforms SPINT in the extreme 1-trial regime ($0.0482$ vs. $-0.0206$) and reaches higher accuracy with lower variance at $K=50$ ($0.4993 \pm 0.0028$ vs. $0.4871 \pm 0.0185$), while SPINT adapts faster at intermediate budgets ($K=5, 10$). Under larger cross-subject variability, however, SPINT remains negative across all trial budgets ($-0.0146$ to $-0.0340$), whereas UT+SPINT improves monotonically with $K$ and reaches $R^2 = 0.3051$ at $K=50$. These results mirror the cross-subject trend observed with NEDS, indicating that UT's condition-agnostic latent interface is particularly beneficial under severe distribution shift and minimal target data.

\end{document}